\documentclass[11pt]{article}

\usepackage[preprint]{acl}
\usepackage{times}
\usepackage{latexsym}
\usepackage[T1]{fontenc}
\usepackage[utf8]{inputenc}
\usepackage{microtype}
\IfFileExists{inconsolata.sty}{\usepackage{inconsolata}}{}
\usepackage{graphicx}
\usepackage{subcaption}
\usepackage{booktabs}
\usepackage{multirow}
\usepackage{adjustbox}

\usepackage{amsmath}
\usepackage{amssymb}
\usepackage{mathtools}
\usepackage{amsthm}
\usepackage[capitalize,noabbrev]{cleveref}
\usepackage{enumitem}
\usepackage{algorithm}
\usepackage{algorithmic}
\renewcommand{\algorithmiccomment}[1]{$\triangleright$~#1}
\usepackage{tikz}
\usepackage{pgfplots}
\pgfplotsset{compat=1.18}
\usetikzlibrary{arrows.meta,positioning,calc,fit,backgrounds,patterns}

\newcommand{\R}{R}                         %
\newcommand{\blk}{B}                       %
\newcommand{\tpp}{\tau}                    %
\newcommand{\cpass}{c}                     %
\newcommand{\ours}{\textsc{LoopLattice}}

\newcommand{\lmax}{\textsc{LoopMax}}
\newcommand{\fg}{\textsc{Floodgates}}
\newcommand{\oursmark}{\textsuperscript{(ours)}}

\definecolor{oursblue}{RGB}{0,104,170}
\definecolor{baseorange}{RGB}{213,94,0}
\definecolor{argray}{RGB}{110,110,110}
\definecolor{draftgreen}{RGB}{0,158,115}
\definecolor{lightgray}{RGB}{225,225,225}
\pgfplotsset{
  ll/.style={
    tick label style={font=\scriptsize}, label style={font=\scriptsize}, title style={font=\scriptsize\bfseries, yshift=-3pt},
    legend style={font=\scriptsize, draw=none, fill=none, inner sep=1pt, legend cell align=left},
    axis line style={line width=0.4pt}, tick style={line width=0.4pt}, major tick length=2pt,
    every axis plot/.append style={line width=0.8pt},
  },
}
\DeclareRobustCommand{\circnum}[1]{\tikz[baseline=(c.base)]\node[circle,draw,inner sep=0.6pt,font=\tiny\bfseries](c){#1};}

\title{Pipelining the Loop Lattice:\\Exact Block-Speculative Decoding for Looped Language Models}
\author{Runguo Li\textsuperscript{1} \qquad Zixiang Ni\textsuperscript{2}\\
\textsuperscript{1}University of Illinois Urbana-Champaign \qquad
\textsuperscript{2}Xi'an Jiaotong University\\
\texttt{runguol2@illinois.edu}}
\hypersetup{pdfauthor={Runguo Li, Zixiang Ni},pdftitle={Pipelining the Loop Lattice: Exact Block-Speculative Decoding for Looped Language Models}}

\begin{document}
\maketitle

\begin{abstract}
Looped language models apply the same layers repeatedly to each token. Block drafters accelerate generation,
but drafting pauses while deeper loops verify a window of tokens. On Ouro-1.4B, simply overlapping these stages
reduces throughput by 14\% relative to a four-block schedule. A single mistake can invalidate work on several
later blocks.
We present \ours{}, a decoder that pipelines existing block drafters without retraining. The drafter reads the
deepest available key and value at each prefix position. Intermediate stages correct tentative tokens, and a
confidence gate decides when the first stage should override the draft. Only the final stage commits tokens in
order, preserving greedy autoregressive decoding in exact arithmetic.
Across seven tasks on an H100, \ours{} improves single-request throughput over the fastest \lmax{} rule per task
by 16\% on Ouro-1.4B and 26\% on Ouro-2.6B in the same engine. Under load, a controller chooses between
pipelined and round-based decoding by estimating how many tokens each schedule commits per pass and how long
each pass takes.
\end{abstract}

\section{Introduction}
\label{sec:intro}

\begin{figure*}[t]
  \centering
  \includegraphics[width=0.96\textwidth]{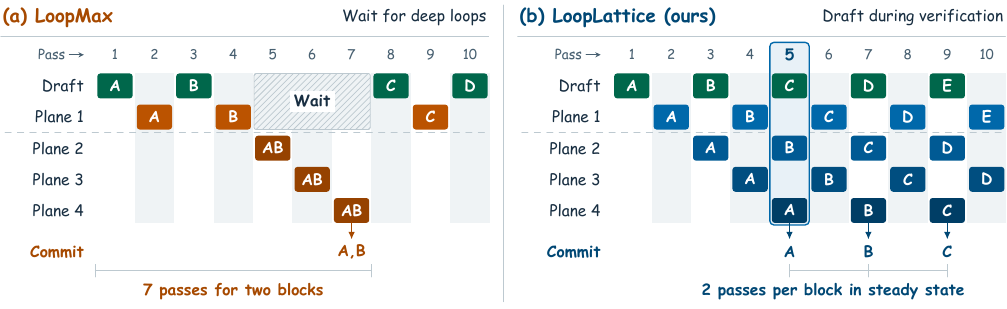}
  \caption{\textbf{Overlapping verification keeps the drafter running.}
  Schematic for four loops with all guesses accepted. Each column is a pass. Letters identify blocks, and AB denotes
  joint verification. (a)~With two blocks per window, \lmax{} pauses the draft chain for three passes (hatched).
  (b)~\ours{} commits one block every two passes in steady state. Pass durations can differ.}
  \label{fig:lattice}
\end{figure*}

A looped language model gains depth by applying the same layers repeatedly to each token~\citep{ouro,huginn}.
In autoregressive (AR) decoding, every repetition delays the next token. Speculative decoding amortises this
cost by checking several proposed tokens together~\citep{leviathan2023,chen2023}. On looped models,
\lmax{} and \fg{} train a drafter that reuses the target's layers and reads its full-depth key--value (KV)
cache to propose a whole block at once~\citep{loopmax,floodgates}.

The drafter then waits. In \cref{fig:lattice}(a), \lmax{} drafts and checks two blocks in four passes through
the shared layers. Three more passes verify the window before drafting resumes. If the drafter could start
the next block during verification, the same seven passes could also advance the next window.

Pipelining poses two problems for a block drafter. First, its inputs are incomplete. A drafter trained to read
the final loop's cache needs a representation of the preceding block while it is still moving through the
model. Pipelined decoders that draft from shallow states~\citep{loopahead,loopd,loopflash} or copy earlier
text~\citep{copyloop,loopskim} have a different dependency. Second, an error early in a long block can
invalidate many later predictions. On Ouro-1.4B, a simple pipeline that lets the first loop override every
disagreement and leaves further checks to the last loop achieves only $0.86\times$ the throughput of a
four-block round (\cref{sec:exp-abl}).

\ours{} starts the next block from the deepest state available at each position. In pass~5 of
\cref{fig:lattice}(b), block~A reaches full depth, block~B reaches the second loop, and the drafter can already
read both to propose~C. On Ouro, the drafter and the first loop can thus start a block every two passes in
steady state. The deeper loops verify earlier blocks in those same passes.

As in a processor pipeline with early branch resolution~\citep{hennessy}, the key decision is when to
discard a tentative continuation. Intermediate readouts catch disagreements
before they reach the last loop~\citep{loopskim}. But a strong block drafter can be more reliable than the
first loop. We compare their confidence and, when the draft wins, prepare a standby block for the alternative.
On Ouro-1.4B, adding intermediate checks brings the pipeline close to the four-block round. Gating first-loop
corrections moves it ahead, and standby blocks raise the gain to $1.17\times$. The last loop alone commits
tokens, in order.

The same trade-off arises under load. Starting more work early increases the number of tokens a pass can
commit, but also increases the cost of a pass. Across five models from four families, we examine how the
balance depends on where the draft is computed. On Ouro-1.4B, a controller uses the two quantities to choose
a schedule as requests share the GPU.

Our contributions are
\begin{itemize}[leftmargin=*,itemsep=1pt,topsep=2pt]
  \item a schedule that pipelines released block drafters with depth-dependent KV reads and in-order commit
  (\cref{sec:method,app:exact}),
  \item a correction rule for long drafts, with an ablation isolating intermediate checks, confidence gating
  and standby blocks (\cref{sec:exp-abl}), and
  \item an analysis of pass cost across models and a load-aware controller. In a common engine, the pipeline
  achieves $1.16\times$ and $1.26\times$ the throughput of the best per-task \lmax{} rule on the two Ouro
  models (\cref{sec:experiments}).
\end{itemize}

\section{Related Work}
\label{sec:related}

\paragraph{What can the drafter read?} LoopSpec and WaveFront start new positions from shallow
predictions~\citep{loopspec,wavefront}. Other pipelines exploit repeated context or cached
states~\citep{loopfill,copyloop,loopcache}. LoopAhead trains a lookahead head on early states, while
LoopD adapts a shallow loop to draft from first-loop KV~\citep{loopahead,loopd}. LoopFlash combines
multi-step shallow self-drafting with history reuse~\citep{loopflash}. We reuse the block drafters of
\lmax{} and \fg{}, supplying their deep KV input position by position as verification advances.

\paragraph{Which continuations survive?} LoopSkim uses intermediate readouts to correct tokens and fixes
sampling noise by position~\citep{loopskim}. LoopAhead and LoopD keep alternative branches in a token tree.
We gate the first correction against the block drafter's confidence and draft a standby continuation when
the original token wins. The difference matters for longer blocks. In LoopD's three-token
experiment, a plain pipeline already improves on alternating drafting and verification~\citep{loopd}.
With the 16-position \lmax{} blocks on Ouro-1.4B, the plain pipeline loses throughput. Our comparison
holds the drafter fixed while changing the correction policy (\cref{tab:abl}).

\paragraph{What work fits in a pass?} We build on PackLoop's row scheduling and cost analysis~\citep{packloop}.
Earlier block methods such as Medusa, EAGLE and DFlash
increase the number of candidates per verification~\citep{medusa,eagle,dflash}. PipeSpec and PaPaSpec overlap proposal and verification across models or devices~\citep{pipespec,papaspec}.
Our scheduler overlaps rows within a looped target on one GPU. Under load, it selects among complete
schedules, complementing methods that vary speculation length~\citep{smartspec,lightspec}.
\Cref{app:related} discusses further connections.

\section{Decoding on the Loop Lattice}
\label{sec:background}

\paragraph{Loops and planes.} A looped model applies a shared stack of layers $L$ times to each token. Each
loop feeds its hidden state to the next, and the final readout predicts the next token. We group the $L$ loops
into $\R$ consecutive \emph{planes} of $L/\R$ loops each. A plane is the unit of scheduling and has a readout
at its end. The underlying loops retain their individual KV states.

Ouro~\citep{ouro} has one loop per plane, with $L=\R=4$. Huginn~\citep{huginn} and
Recurrent-Llama~\citep{retrofit} run a recurrent core between input and output layers. We group their 32 core
iterations into four planes of eight, applying the output layers for each readout. On Dory~\citep{dory} we
use one plane per loop at two or four loops.

\paragraph{The lattice.} Cell $(t,r)$ processes position $t$ on plane $r$. It needs the input token, the
output of the preceding plane at $t$, and the KV states of earlier positions at the corresponding depth.
A \emph{target pass} advances a row of consecutive positions on each active plane. Inputs from the preceding
plane must be ready at the start of the pass. Within a row, causal attention lets each position use the KV
states of earlier positions computed in that same pass.

AR decoding waits for the final prediction at $t$ before starting position $t+1$ and takes $\R$ target
passes per token. A speculative schedule guesses the missing tokens and advances multiple rows at once.
With one request, reading weights accounts for much of a pass, so processing a row of guesses can cost little
more than processing one token. As more requests share the GPU, the number of cells and KV rows matters
increasingly~\citep{packloop}.

\begin{figure*}[t]
  \centering
  \includegraphics[width=0.96\textwidth]{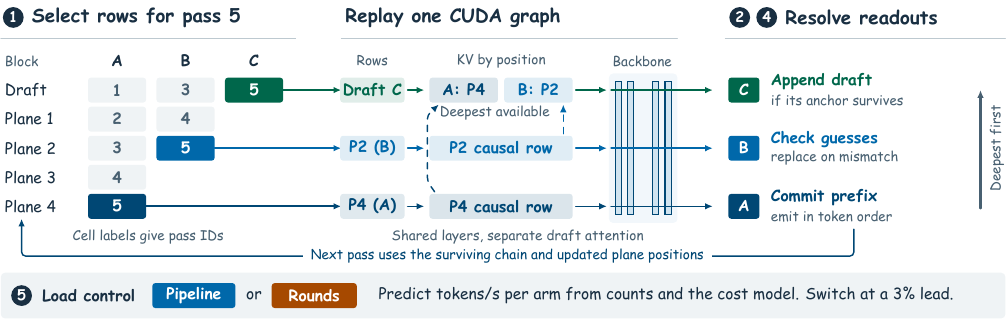}
  \caption{\textbf{The drafter can read B before B reaches full depth.}
  Schematic of pass~5 in \cref{fig:lattice}(b) on Ouro. Dashed arrows show KV writes before attention in
  each layer. C reads A at plane~4 and B at plane~2. Solid arrows show data flow and the return of
  surviving state to the host. Readouts are resolved from the deepest plane up.}
  \label{fig:engine}
\end{figure*}

\paragraph{Blocks and rounds.} A block in our engine has $\blk=16$ positions, one anchor token followed by
15 masked positions for which the drafter proposes tokens in parallel. A \lmax{} round checks the block with
the first plane. If enough tokens agree, it can start another block from the first correction or the next
prediction. The deeper planes then verify the window together (\cref{fig:lattice}(a)).
\fg{} verifies a block at full depth and can refine its proposals with extra drafting passes before
verification~\citep{floodgates}. Both schedules wait for the verified prefix before starting a new round.

\section{Pipelining the Loop Lattice}
\label{sec:method}

\ours{} maintains a chain of tentative tokens after the committed prefix. We describe one request on Ouro
(\cref{alg:pass}) and then give the variants for other models. \Cref{fig:engine} follows blocks A, B and C
through pass~5 of \cref{fig:lattice}(b).

\subsection{The schedule}
\begin{figure*}[t]
  \centering
  \includegraphics[width=0.98\textwidth]{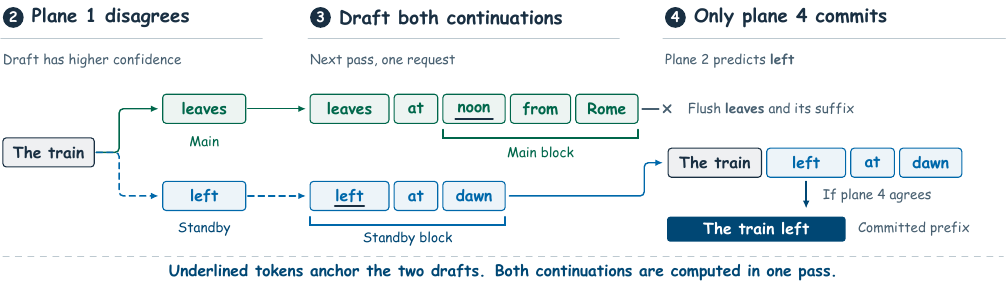}
  \caption{\textbf{The drafter keeps its token while a standby block covers the alternative.}
  The drafter favours \emph{leaves} more strongly than plane~1 favours \emph{left}.
  The next pass drafts from both \emph{noon} and \emph{left}. When plane~2 selects \emph{left},
  verification can continue from \emph{at dawn} without another draft pass. Plane~4 commits the tokens in order.}
  \label{fig:standby}
\end{figure*}

\paragraph{\circnum{1} Pipeline.} The chain starts with the first token predicted at the end of the prompt.
This token is the anchor for the first draft. Plane~1 checks the anchor and its proposed continuation in the
next pass. If the block survives, the prediction at its last position anchors the next block. Each deeper
plane advances over the positions the preceding plane finished in earlier passes. With all guesses accepted,
a block starts every two passes, one for drafting and one for checking. A \lmax{} round with $m$ blocks per
window takes $2+(\R-1)/m$ passes per block.

\paragraph{Reading an unfinished prefix.} In pass~5, C needs the KV of B, yet B is only at plane~2.
We give the drafter the deepest KV available at each position. The last plane's cache stores this view.
When a shallower plane advances, it writes each layer's KV to its own cache and to the corresponding
positions in the last cache. Writes precede attention within each layer, so C sees A at plane~4 and B at
plane~2 in the same pass. The last plane reads its completed prefix and the causal part of its own row.
Shallower writes lie beyond that row. Draft blocks use separate temporary slots, keeping speculative KV
out of the target's causal history.

\paragraph{\circnum{2} Resolving disagreements.} We process the readouts deepest first. When an intermediate
plane predicts a different token at position $j$, we replace the token, discard its continuation and
invalidate computed cells from $j$ onward. This also cancels the shallower rows of the current pass.
On plane~1 we compare the probabilities assigned by the two predictors to their respective choices.
Plane~1 overrides the draft only if its probability is at least as high as the drafter's.

\paragraph{\circnum{3} Standby blocks.} When the draft wins, the alternative can still prove useful.
In \cref{fig:standby}, plane~1 prefers \emph{left} but the drafter is more confident in \emph{leaves}.
In the next pass we draft from both the main anchor and \emph{left}. If a deeper plane selects \emph{left},
the continuation \emph{at dawn} is ready. We keep up to two alternatives per request and enable standby
drafting with at most two requests in flight (\cref{app:load}).

\paragraph{\circnum{4} In-order commit.} Once positions through $i$ are committed, the last plane's readout
at $i$ commits token $i+1$. Each replacement invalidates every target state that depended on the old token.
Thus, in exact arithmetic, the last plane sees the same causal prefix as AR decoding and commits the same
next token (\cref{app:exact}). For sampling, all readouts use the same Gumbel noise for each request,
position and vocabulary entry~\citep{loopskim,cpd}. The argument applies with this shared draw and the
same sampling rule (\cref{app:sampling}).

\paragraph{\circnum{5} Load-aware control.} As more requests share a GPU, a long speculative suffix costs
more to process. Our controller on Ouro chooses among the pipeline, a single-block \lmax{} round and a
narrowed round that verifies only a prefix likely to survive. For each tentative position the narrowed round estimates the chance that all
tokens through that position will be accepted. It truncates verification when this probability falls
below 0.1. When leaving the pipeline, the controller clears standby blocks and finishes verifying pending
rows before handing off the request.

How can the controller compare schedules that are currently idle? It runs each alternative for short
stretches, alternating the two round rules on adjacent windows to reduce variation due to the text.
For each arm it pools counts of tokens, cells and rows per request per pass across loads. When the
load changes, these counts provide a starting estimate of the amount of work each arm will do.

The controller prices that work at the current load using a per-GPU calibration on synthetic passes.
It adds a correction for the difference between predicted and measured pass time for that arm, then
divides estimated tokens per pass by estimated pass time. At a new load it selects the highest predicted
rate available. Within a load it requires a 3\% advantage and a minimum dwell time before switching
(\cref{app:load}).

\subsection{When pipelining pays}
\label{sec:cost}

Acceptance alone cannot determine speed~\citep{oracle,steplevel}. Write $\tpp$ for committed tokens per
pass and $\cpass$ for mean time per pass, counting target-only, draft-only and merged passes. Relative to
a reference schedule, the speedup is
\begin{equation}
  \label{eq:ratio}
  S = \frac{\tpp_{\text{pipe}}}{\tpp_{\text{ref}}}
      \cdot \frac{\cpass_{\text{ref}}}{\cpass_{\text{pipe}}}.
\end{equation}
Pipelining improves throughput when the relative increase in tokens per pass exceeds the relative increase
in time per pass. The design of the drafter affects both quantities.

\paragraph{Merged draft.} On Ouro, the \lmax{} drafter reuses the frozen backbone with its own attention
projections. Merging drafting and verification lets them share a pass, but that pass must read a second set
of attention weights.

\paragraph{Separate draft.} On Huginn and Recurrent-Llama, a short draft pass alternates with target
passes. On Huginn it reads about a third of the weights of a target pass. The pipeline can therefore have
a lower mean pass time than a round. With these \fg{} drafters we use the first plane's correction on
every disagreement and omit standby blocks.

\paragraph{Trained exit.} On Dory the first plane predicts the next token directly. Each pass can advance
the first plane by one position while deeper planes check earlier guesses. This variant requires no draft
cells, confidence gate or standby blocks.

\subsection{Engine}
\label{sec:engine}

We implement AR decoding, synchronous verification and pipelining in a common engine for each target.
For each request the host tracks the last position read by each plane. The gap between two adjacent
frontiers gives the number of positions ready for the deeper plane. After a correction at $j$, each
frontier retreats to at most $j-1$. The next pass overwrites stale cache entries as the corrected
chain advances, so rollback requires no copy of the prefix.
A row table groups work by plane and request. We round row widths up to a small set of sizes and replay a
CUDA graph for each resulting pass shape. On Ouro the same kernels run the pipeline and four \lmax{}
rules that allow one, two, four or unlimited blocks per window. This comparison isolates scheduling.
We also time the released decoders separately to measure the combined effect of scheduling and implementation.

\section{Experiments}
\label{sec:experiments}

\paragraph{Setup.} We time decoding on a single H100 NVL, with Dory on an RTX 3090 and the load study on
both GPUs. We use greedy BF16 decoding unless specified. For Ouro we use the seven \lmax{} tasks and up to
512 new tokens. For Huginn and Recurrent-Llama we use the five \fg{} tasks and up to 192 and 512 tokens,
respectively. Dory uses 128 new tokens on GSM8K and HumanEval. \Cref{app:tasks} details prompt selection
and stopping rules.

\paragraph{Measurement.} Throughput is total generated tokens divided by total decoding time, excluding
prefill and the first token. On Ouro we keep the faster of two timed runs per prompt and schedule for
single requests, and per stream and schedule under load. We report the spread between repetitions in
\cref{app:timing}. For the other models we record one measurement after warm-up. Standard errors and
95\% intervals use paired bootstrap over prompts.

\subsection{Single request}
\label{sec:exp-single}
\begin{table*}[t]
  \centering
  \caption{\textbf{\ours{} is fastest on 23 of 24 model--task pairs and ties on the last.} Speedup over AR for greedy
  single-request decoding on an H100. Percentages give the change in throughput against the round with the same
  drafter in our engine: the fastest \lmax{} rule for each task on Ouro (windows of one, two, four or unlimited
  blocks) and a synchronous round on Huginn and Recurrent-Llama. Geometric means carry a standard error from 2,000
  paired bootstrap draws over prompts; per task it is at most 7\% of the speedup. AR is our engine's, except on
  Recurrent-Llama, where \fg{}'s is faster. Released systems run unmodified in their own engines on the same
  prompts (\cref{app:e2e,app:ext,app:fg}).}
  \label{tab:single}
  \scriptsize
  \setlength{\tabcolsep}{2.5pt}
  \begin{adjustbox}{max width=\textwidth}
  \begin{tabular}{llcccccccc}
    \toprule
    Model & Method & GSM8K & MATH-500 & AIME25 & HumanEval & MBPP & BBH & MT-Bench & Geo.\ mean \\
    \midrule
    \multirow{7}{*}{Ouro-1.4B} & LoopSpec-1 & 2.31 {\tiny\color{baseorange}($-$69\%)} & 2.18 {\tiny\color{baseorange}($-$65\%)} & 2.21 {\tiny\color{baseorange}($-$61\%)} & 2.65 {\tiny\color{baseorange}($-$74\%)} & 2.29 {\tiny\color{baseorange}($-$57\%)} & 2.17 {\tiny\color{baseorange}($-$71\%)} & 1.71 {\tiny\color{baseorange}($-$46\%)} & 2.20\,{\tiny$\pm$0.01} {\tiny\color{baseorange}($-$64\%)} \\
 & LoopSpec-2 & 2.47 {\tiny\color{baseorange}($-$67\%)} & 2.36 {\tiny\color{baseorange}($-$62\%)} & 2.64 {\tiny\color{baseorange}($-$54\%)} & 2.94 {\tiny\color{baseorange}($-$71\%)} & 2.70 {\tiny\color{baseorange}($-$49\%)} & 2.50 {\tiny\color{baseorange}($-$67\%)} & 2.19 {\tiny\color{baseorange}($-$31\%)} & 2.53\,{\tiny$\pm$0.01} {\tiny\color{baseorange}($-$59\%)} \\
 & CopyLoop & 2.94 {\tiny\color{baseorange}($-$61\%)} & 2.52 {\tiny\color{baseorange}($-$59\%)} & 2.72 {\tiny\color{baseorange}($-$52\%)} & 5.25 {\tiny\color{baseorange}($-$48\%)} & 2.48 {\tiny\color{baseorange}($-$53\%)} & 3.08 {\tiny\color{baseorange}($-$59\%)} & 1.73 {\tiny\color{baseorange}($-$46\%)} & 2.81\,{\tiny$\pm$0.03} {\tiny\color{baseorange}($-$54\%)} \\
 & LoopAhead & 2.61 {\tiny\color{baseorange}($-$65\%)} & 2.45 {\tiny\color{baseorange}($-$60\%)} & 2.26 {\tiny\color{baseorange}($-$61\%)} & 2.71 {\tiny\color{baseorange}($-$73\%)} & 2.63 {\tiny\color{baseorange}($-$51\%)} & 2.81 {\tiny\color{baseorange}($-$63\%)} & 1.60 {\tiny\color{baseorange}($-$50\%)} & 2.40\,{\tiny$\pm$0.02} {\tiny\color{baseorange}($-$61\%)} \\
 & \lmax{} (released) & 6.07 {\tiny\color{baseorange}($-$19\%)} & 5.40 {\tiny\color{baseorange}($-$13\%)} & 5.09 {\tiny\color{baseorange}($-$11\%)} & 8.79 {\tiny\color{baseorange}($-$13\%)} & 3.83 {\tiny\color{baseorange}($-$28\%)} & 6.62 {\tiny\color{baseorange}($-$12\%)} & 2.64 {\tiny\color{baseorange}($-$17\%)} & 5.17\,{\tiny$\pm$0.06} {\tiny\color{baseorange}($-$16\%)} \\
 & \lmax{} (our engine) & 7.46 {\tiny(--)} & 6.21 {\tiny(--)} & 5.72 {\tiny(--)} & 10.08 {\tiny(--)} & 5.31 {\tiny(--)} & 7.53 {\tiny(--)} & 3.17 {\tiny(--)} & 6.16\,{\tiny$\pm$0.07} {\tiny(--)} \\
 & \ours{}\oursmark & \textbf{8.60} {\tiny\color{draftgreen}(+15\%)} & \textbf{7.23} {\tiny\color{draftgreen}(+17\%)} & \textbf{6.97} {\tiny\color{draftgreen}(+22\%)} & \textbf{12.60} {\tiny\color{draftgreen}(+25\%)} & \textbf{6.43} {\tiny\color{draftgreen}(+21\%)} & \textbf{8.62} {\tiny\color{draftgreen}(+14\%)} & \textbf{3.18} {\tiny\color{draftgreen}(+0.4\%)} & \textbf{7.16}\,{\tiny$\pm$0.11} {\tiny\color{draftgreen}(+16\%)} \\
\midrule
\multirow{7}{*}{Ouro-2.6B} & LoopSpec-1 & 2.70 {\tiny\color{baseorange}($-$67\%)} & 2.50 {\tiny\color{baseorange}($-$61\%)} & 2.64 {\tiny\color{baseorange}($-$61\%)} & 3.00 {\tiny\color{baseorange}($-$73\%)} & 2.73 {\tiny\color{baseorange}($-$56\%)} & 2.50 {\tiny\color{baseorange}($-$71\%)} & 2.30 {\tiny\color{baseorange}($-$40\%)} & 2.62\,{\tiny$\pm$0.01} {\tiny\color{baseorange}($-$63\%)} \\
 & LoopSpec-2 & 2.64 {\tiny\color{baseorange}($-$67\%)} & 2.48 {\tiny\color{baseorange}($-$61\%)} & 2.62 {\tiny\color{baseorange}($-$62\%)} & 2.82 {\tiny\color{baseorange}($-$75\%)} & 2.64 {\tiny\color{baseorange}($-$58\%)} & 2.47 {\tiny\color{baseorange}($-$71\%)} & 2.38 {\tiny\color{baseorange}($-$38\%)} & 2.57\,{\tiny$\pm$0.01} {\tiny\color{baseorange}($-$63\%)} \\
 & CopyLoop & 3.33 {\tiny\color{baseorange}($-$59\%)} & 2.88 {\tiny\color{baseorange}($-$55\%)} & 3.19 {\tiny\color{baseorange}($-$53\%)} & 5.57 {\tiny\color{baseorange}($-$50\%)} & 2.87 {\tiny\color{baseorange}($-$54\%)} & 3.55 {\tiny\color{baseorange}($-$58\%)} & 2.33 {\tiny\color{baseorange}($-$40\%)} & 3.28\,{\tiny$\pm$0.03} {\tiny\color{baseorange}($-$53\%)} \\
 & LoopAhead & 2.96 {\tiny\color{baseorange}($-$63\%)} & 2.80 {\tiny\color{baseorange}($-$56\%)} & 2.72 {\tiny\color{baseorange}($-$60\%)} & 3.17 {\tiny\color{baseorange}($-$72\%)} & 3.15 {\tiny\color{baseorange}($-$50\%)} & 3.35 {\tiny\color{baseorange}($-$61\%)} & 2.10 {\tiny\color{baseorange}($-$46\%)} & 2.86\,{\tiny$\pm$0.02} {\tiny\color{baseorange}($-$59\%)} \\
 & \lmax{} (released) & 6.04 {\tiny\color{baseorange}($-$25\%)} & 5.55 {\tiny\color{baseorange}($-$14\%)} & 5.76 {\tiny\color{baseorange}($-$16\%)} & 9.43 {\tiny\color{baseorange}($-$16\%)} & 4.52 {\tiny\color{baseorange}($-$28\%)} & 7.27 {\tiny\color{baseorange}($-$14\%)} & 3.14 {\tiny\color{baseorange}($-$19\%)} & 5.67\,{\tiny$\pm$0.08} {\tiny\color{baseorange}($-$19\%)} \\
 & \lmax{} (our engine) & 8.08 {\tiny(--)} & 6.43 {\tiny(--)} & 6.82 {\tiny(--)} & 11.21 {\tiny(--)} & 6.27 {\tiny(--)} & 8.51 {\tiny(--)} & 3.86 {\tiny(--)} & 6.99\,{\tiny$\pm$0.09} {\tiny(--)} \\
 & \ours{}\oursmark & \textbf{10.07} {\tiny\color{draftgreen}(+25\%)} & \textbf{8.10} {\tiny\color{draftgreen}(+26\%)} & \textbf{8.81} {\tiny\color{draftgreen}(+29\%)} & \textbf{14.59} {\tiny\color{draftgreen}(+30\%)} & \textbf{7.97} {\tiny\color{draftgreen}(+27\%)} & \textbf{10.75} {\tiny\color{draftgreen}(+26\%)} & \textbf{4.70} {\tiny\color{draftgreen}(+22\%)} & \textbf{8.84}\,{\tiny$\pm$0.13} {\tiny\color{draftgreen}(+26\%)} \\
\midrule
\multirow{4}{*}{Huginn-0125} & \fg{}, 1 block & 3.96 {\tiny\color{baseorange}($-$9\%)} & 4.31 {\tiny\color{baseorange}($-$5\%)} & -- & 4.37 {\tiny\color{baseorange}($-$7\%)} & 3.61 {\tiny\color{baseorange}($-$9\%)} & 3.39 {\tiny\color{baseorange}($-$4\%)} & -- & 3.91\,{\tiny$\pm$0.04} {\tiny\color{baseorange}($-$7\%)} \\
 & \fg{}, elastic & 4.16 {\tiny\color{baseorange}($-$4\%)} & 4.53 {\tiny\color{baseorange}($-$0.4\%)} & -- & 5.57 {\tiny\color{draftgreen}(+18\%)} & 4.84 {\tiny\color{draftgreen}(+22\%)} & 5.41 {\tiny\color{draftgreen}(+53\%)} & -- & 4.88\,{\tiny$\pm$0.03} {\tiny\color{draftgreen}(+16\%)} \\
 & Synchronous round & 4.34 {\tiny(--)} & 4.55 {\tiny(--)} & -- & 4.72 {\tiny(--)} & 3.96 {\tiny(--)} & 3.54 {\tiny(--)} & -- & 4.20\,{\tiny$\pm$0.04} {\tiny(--)} \\
 & \ours{}\oursmark & \textbf{5.97} {\tiny\color{draftgreen}(+38\%)} & \textbf{6.62} {\tiny\color{draftgreen}(+46\%)} & -- & \textbf{11.36} {\tiny\color{draftgreen}(+141\%)} & \textbf{8.61} {\tiny\color{draftgreen}(+117\%)} & \textbf{7.55} {\tiny\color{draftgreen}(+113\%)} & -- & \textbf{7.82}\,{\tiny$\pm$0.08} {\tiny\color{draftgreen}(+86\%)} \\
\midrule
\multirow{4}{*}{\shortstack[l]{Recurrent-\\Llama-3.2}} & \fg{}, 1 block & 4.58 {\tiny\color{draftgreen}(+21\%)} & 4.88 {\tiny\color{draftgreen}(+24\%)} & -- & 4.87 {\tiny\color{draftgreen}(+17\%)} & 4.02 {\tiny\color{draftgreen}(+18\%)} & 4.10 {\tiny\color{draftgreen}(+25\%)} & -- & 4.47\,{\tiny$\pm$0.06} {\tiny\color{draftgreen}(+21\%)} \\
 & \fg{}, elastic & 5.92 {\tiny\color{draftgreen}(+56\%)} & 6.81 {\tiny\color{draftgreen}(+73\%)} & -- & 7.44 {\tiny\color{draftgreen}(+80\%)} & 6.59 {\tiny\color{draftgreen}(+93\%)} & 7.42 {\tiny\color{draftgreen}(+126\%)} & -- & 6.81\,{\tiny$\pm$0.05} {\tiny\color{draftgreen}(+84\%)} \\
 & Synchronous round & 3.79 {\tiny(--)} & 3.94 {\tiny(--)} & -- & 4.15 {\tiny(--)} & 3.42 {\tiny(--)} & 3.29 {\tiny(--)} & -- & 3.70\,{\tiny$\pm$0.06} {\tiny(--)} \\
 & \ours{}\oursmark & \textbf{7.85} {\tiny\color{draftgreen}(+107\%)} & \textbf{8.96} {\tiny\color{draftgreen}(+127\%)} & -- & \textbf{10.20} {\tiny\color{draftgreen}(+146\%)} & \textbf{7.98} {\tiny\color{draftgreen}(+134\%)} & \textbf{7.82} {\tiny\color{draftgreen}(+138\%)} & -- & \textbf{8.52}\,{\tiny$\pm$0.14} {\tiny\color{draftgreen}(+130\%)} \\
    \bottomrule
  \end{tabular}
  \end{adjustbox}
\end{table*}

\Cref{tab:single} separates gains from changing the schedule in our engine (the percentages) from gains
over released systems (the other rows). On Recurrent-Llama, for example, the pipeline achieves $2.30\times$ the
throughput of a synchronous round using the same drafter and $1.25\times$ that of \fg{}'s elastic drafting, which
spends extra passes refining the block before verification (\cref{app:fg}).

\paragraph{Ouro.} Across seven tasks, \ours{} achieves $7.2\times$ and $8.8\times$ AR throughput on
Ouro-1.4B and Ouro-2.6B (\cref{tab:single}). On the smaller model the gain over the best \lmax{} rule
ranges from a tie on MT-Bench to 25\% on HumanEval. The longer accepted prefixes in code give the pipeline
more useful work per pass. On the larger model the gain persists across all seven tasks, including MT-Bench.
On CNN/DailyMail summarisation, outside this suite, the smaller model gains 9\% (\cref{app:cnndm}).

The choice of engine also matters on Ouro. Even with the same round structure, our fastest rule is
$1.12$--$1.39\times$ as fast as the released \lmax{} server. Part of that difference is visible in AR
decoding alone (\cref{app:e2e}). We therefore use the same-engine rules throughout the ablation.

We also time the released pipelines of CopyLoop~\citep{copyloop}, LoopSpec~\citep{loopspec} and
LoopAhead~\citep{loopahead}. We run each system on the same GPU and prompts and select the fastest
one for each task. Relative to that system, \ours{} achieves $2.4\times$ the throughput on Ouro-1.4B
and $2.7\times$ on Ouro-2.6B. \Cref{app:ext} also normalises throughput by each engine's own AR rate.

\paragraph{Other models.} The smallest lead over elastic drafting on both 32-loop models occurs on BBH,
where refinement helps \fg{} most (\cref{app:fg}). On Dory-4B (RTX 3090), pipelining is $1.45\times$ as fast
as AR with two loops and $2.28\times$ with four, so four pipelined loops outrun two loops of AR. In this small comparison, our AR implementation and native vLLM~\citep{vllm}
agree within 2\% in throughput (\cref{app:dory}).

\subsection{Where the time goes}
\label{sec:exp-cost}

\begin{figure}[t]
  \centering
  \begin{tikzpicture}
    \begin{axis}[ll,
      width=\columnwidth, height=6.0cm,
      xmin=1, xmax=3.9, ymin=0.8, ymax=1.75,
      xlabel={tokens per pass, relative to the baseline},
      ylabel={time per pass, relative},
      xtick={1,1.5,2,2.5,3,3.5}, ytick={0.8,1.0,1.2,1.4,1.6},
      yticklabel style={/pgf/number format/fixed, /pgf/number format/precision=1, /pgf/number format/fixed zerofill},
      clip=true,
    ]
      \foreach \s/\lab in {1.25/1.25, 1.5/1.5, 2/2, 2.5/2.5} {
        \edef\tmp{\noexpand\addplot[domain=1:3.9, samples=2, argray!60, densely dashed, line width=0.4pt, forget plot] {x/\s};}
        \tmp
      }
      \addplot[domain=1:1.75,samples=2,argray,line width=.8pt,forget plot] {x};
      \foreach \s in {1, 1.25, 1.5, 2} {
        \edef\tmp{\noexpand\node[font=\noexpand\tiny, text=argray, anchor=west] at (axis cs:{1.66*\s+0.02},1.66) {$\s\times$};}
        \tmp
      }
      \node[fill=white,inner sep=.5pt,font=\tiny, text=argray, anchor=north east] at (axis cs:3.88,1.53) {$2.5\times$};
      \addplot[only marks, mark=*, mark size=1.5pt, oursblue] coordinates {
        (1.45,1.25) (1.47,1.26) (1.54,1.26) (1.53,1.22) (1.49,1.23) (1.45,1.27) (1.29,1.28)};
      \label{pl:o14}
      \addplot[only marks, mark=square*, mark size=1.4pt, oursblue!60] coordinates {
        (1.50,1.21) (1.54,1.22) (1.57,1.22) (1.54,1.18) (1.48,1.16) (1.56,1.23) (1.50,1.23)};
      \label{pl:o26}
      \addplot[only marks, mark=triangle*, mark size=2pt, draftgreen] coordinates {(1.20,0.87) (1.28,0.88) (2.14,0.89) (1.90,0.87) (1.96,0.92)};
      \label{pl:hug}
      \addplot[only marks, mark=triangle, mark size=2pt, draftgreen] coordinates {(1.97,0.95) (2.15,0.95) (2.31,0.94) (2.19,0.94) (2.31,0.97)};
      \label{pl:rl}
      \addplot[only marks, mark=diamond*, mark size=2pt, black!70] coordinates {(1.90,1.32) (1.94,1.33) (3.64,1.61) (3.70,1.62)};
      \label{pl:dory}
      \node[fill=white,font=\scriptsize, text=oursblue, anchor=south west, align=left, inner sep=1pt] at (axis cs:1.03,1.36)
        {\textbf{draft in target pass}\\Ouro-1.4B \ref{pl:o14}, Ouro-2.6B \ref{pl:o26}};
      \node[fill=white,font=\scriptsize, text=draftgreen, anchor=north west, align=left, inner sep=1pt] at (axis cs:2.42,1.06)
        {\textbf{draft pass of its own}\\Huginn \ref{pl:hug}, Recurrent-Llama \ref{pl:rl}};
      \node[fill=white,font=\scriptsize, text=black!70, anchor=north west, align=left, inner sep=1pt] at (axis cs:2.02,1.31)
        {\textbf{no drafter}\\Dory \ref{pl:dory}: 2 loops, 4 loops (top right)};
    \end{axis}
  \end{tikzpicture}
  \caption{\textbf{Pipelining wins below the solid break-even line.}
  Each point compares a model and task with the same-engine round of \cref{tab:single}, and Dory with AR.
  Horizontal divided by vertical coordinate gives speedup (\cref{eq:ratio}). Dashed lines mark equal
  speedup. Separate draft passes lower mean pass time on both 32-loop models.}
  \label{fig:ratio}
\end{figure}
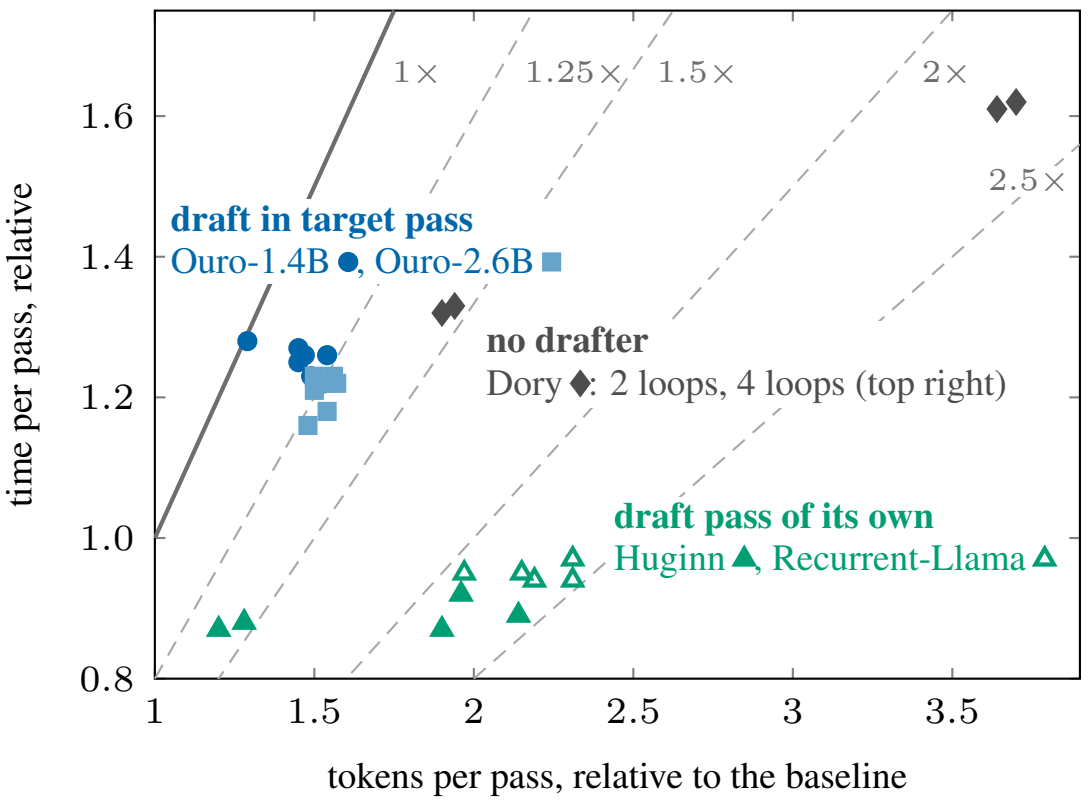

\begin{table}[t]
  \centering
  \caption{\textbf{The pipeline commits $1.48\times$ as many tokens per pass at $1.25\times$ the cost.}
  Ouro-1.4B, H100, pooled over six tasks excluding MT-Bench, versus the four-block rule.
  Time per pass is measured. Indented rows are fitted components in ms (\cref{app:fit}).}
  \label{tab:cost}
  \footnotesize
  \setlength{\tabcolsep}{2.5pt}
\begin{adjustbox}{max width=\linewidth}
  \begin{tabular}{lccc}
    \toprule
    & AR & 4 blocks & pipeline\oursmark \\
    \midrule
    tokens per pass                & 0.25 & 1.92 & 2.84 \\
    ms per pass                    & 1.70 & 1.88 & 2.35 \\
    \quad fixed part               & 1.70 & 1.64 & 1.91 \\
    \quad cells                    & 0.01 & 0.25 & 0.46 \\
    target / draft / merged (\%)   & 100/0/0 & 75/25/0 & 44/5/51 \\
    cells per pass                 & 1 & 19.7 & 31.0 \\
    \bottomrule
  \end{tabular}
\end{adjustbox}
\end{table}

On Ouro-1.4B, the pipeline commits more tokens per pass but spends longer on each pass.
Dividing the two ratios in \cref{tab:cost} gives a measured $1.18\times$ speedup over the fixed four-block
round on the pooled six-task workload. This differs from the seven-task geometric mean against a rule
chosen separately for each task in \cref{tab:single}.

Half the pipeline's passes on this workload carry both draft and target rows. Each such pass reads the
drafter's attention weights, and the pipeline also processes more cells. The fitted decomposition in
\cref{tab:cost} attributes extra time to both sources. On Ouro-2.6B the relative increase in time per pass
is smaller, helping the pipeline retain more of its gain in tokens per pass (\cref{fig:ratio}).

The two factors also explain the difference between writing code and answering a dialogue prompt.
On HumanEval with Ouro-1.4B, the pipeline commits $1.53\times$ as many tokens per pass as the best
round, and a pass takes $1.22\times$ as long. On MT-Bench, the corresponding ratios are $1.29\times$
and $1.28\times$. Almost the entire gain from overlapping work goes into processing additional cells
and reading the draft weights.

On Huginn and Recurrent-Llama, short draft passes reduce mean pass time by 3--13\% relative to synchronous
verification. The speedup therefore exceeds the ratio of tokens per pass. On Dory, a trained first-loop
exit makes overlap useful even with two loops. Nanbeige4.3-3B also has two loops but lacks a trained
first-loop exit, limiting this route to early guesses.

For mixture-of-experts models, cells at different positions can activate different experts~\citep{loopseer}.
On the released Inkling~2~Mini checkpoint the pipeline would read more weight bytes per token than AR.
\Cref{app:inkling} compares weight traffic on this model and a research checkpoint.

\subsection{What each component adds}
\label{sec:exp-abl}

\begin{table}[t]
  \centering
  \caption{\textbf{Confidence gating brings the pipeline ahead of rounds.} Ouro-1.4B, H100, single request.
  Speedup over the four-block rule is a geometric mean across seven tasks. Per-pass columns are arithmetic
  means of task averages. \Cref{tab:abl-full} gives intervals.}
  \label{tab:abl}
  \footnotesize
  \setlength{\tabcolsep}{2.5pt}
\begin{adjustbox}{max width=\linewidth}
  \begin{tabular}{lcccc}
    \toprule
    & speedup & range & tok/pass & ms/pass \\
    \midrule
    4 blocks (round)           & 1    & --         & 1.78 & 1.83 \\
    pipeline only (\circnum{1})& 0.86 & 0.71--1.04 & 1.86 & 2.17 \\
    + middle planes (\circnum{2})    & 0.98 & 0.83--1.14 & 2.21 & 2.26 \\
    + gate on plane~1          & 1.13 & 0.98--1.23 & 2.52 & 2.26 \\
    + standby (\circnum{3})\oursmark & \textbf{1.17} & 1.01--1.25 & 2.63 & 2.28 \\
    \bottomrule
  \end{tabular}
\end{adjustbox}
\end{table}

\paragraph{Why overlap alone loses.} The bare pipeline in \cref{tab:abl} accepts every correction from
plane~1. Errors that survive or arise at that check persist until plane~4, three passes later. The work
discarded in the meantime leaves the pipeline with only 4\% more committed tokens per pass at a 19\%
higher cost. Corrections at planes~2 and~3 shorten this delay. They bring the pipeline back to within
2\% of the four-block round.

\begin{table}[t]
  \centering
  \caption{\textbf{The more confident predictor wins more often.} First-plane disagreements on correct
  prefixes in an Ouro-1.4B diagnostic run on an RTX 4090. Columns identify whose token matches AR. Bold counts are
  correct choices by the confidence gate.}
  \label{tab:gate}
  \footnotesize
  \setlength{\tabcolsep}{3pt}
  \begin{tabular}{lrrrr}
    \toprule
    higher confidence & plane 1 & draft & neither & total \\
    \midrule
    plane 1 & \textbf{421} & 38 & 31 & 490 \\
    drafter & 359 & \textbf{737} & 424 & 1,520 \\
    \midrule
    total & 780 & 775 & 455 & 2,010 \\
    \bottomrule
  \end{tabular}
\end{table}

\paragraph{Who is right when plane~1 disagrees?} We recorded plane~1 and draft predictions in an
FP32 development run with the gate enabled and standby disabled. We used 12 prompts each from GSM8K,
MATH-500, HumanEval and MT-Bench, with up to 256 new tokens. We count a disagreement only when the
preceding tokens match AR, so both predictions refer to the same prefix.

On these decisions, always taking either predictor would select the AR token about 39\% of the time
(\cref{tab:gate}). The probability comparison selects it 57.6\% of the time. The asymmetry explains the
role of standby blocks. When plane~1 wins the confidence comparison, the drafter is rarely correct.
When the drafter wins, plane~1 still has the correct token in 359 cases. A standby block lets the system
recover that alternative without committing to it. These counts describe choices along a fixed trace.
\Cref{tab:abl} measures how the full decoding trajectory changes under each rule.

\paragraph{When to trust the draft.} In the seven-task timing study, the confidence gate raises committed tokens per pass from 2.21 to
2.52 while mean pass time holds at 2.26\,ms. It improves throughput on every task, bringing the geometric
mean above the four-block round. Standby blocks add a further 3\% in throughput. They spend extra draft
cells on a specific outcome, a deeper plane confirming the first plane's alternative.

\subsection{Under load}
\label{sec:exp-load}

\begin{figure}[t]
  \centering
  \begin{tikzpicture}
    \begin{axis}[ll, name=h100,
      width=0.56\columnwidth, height=4.6cm,
      xmode=log, log basis x=2, xmin=0.8, xmax=40, ymin=0.78, ymax=1.27,
      xtick={1,2,4,8,16,32}, xticklabels={1,2,4,8,16,32}, ytick={0.8,0.9,1.0,1.1,1.2},
      yticklabel style={/pgf/number format/fixed, /pgf/number format/precision=1, /pgf/number format/fixed zerofill},
      xlabel={requests in flight}, ylabel={speed over best \lmax{} rule},
      title={H100},
      legend to name=loadlegend, legend columns=3,
      legend style={/tikz/every even column/.append style={column sep=5pt}},
    ]
      \addplot[argray, line width=0.4pt, forget plot] coordinates {(0.8,1) (40,1)};
      \addplot[oursblue, mark=*, mark size=1.3pt] coordinates {(1,1.16) (2,1.10) (4,1.03) (8,0.95) (16,0.88) (32,0.83)};
      \addlegendentry{pipeline}
      \addplot[baseorange, densely dashed, mark=square*, mark size=1.2pt, mark options={solid}] coordinates {(1,0.92) (2,0.95) (4,0.98) (8,1.01) (16,1.05) (32,1.13)};
      \addlegendentry{narrowed round}
      \addplot[black, line width=1.3pt, mark=o, mark size=2.2pt, mark options={line width=0.6pt}] coordinates {(1,1.15) (2,1.09) (4,1.04) (8,1.03) (16,1.05) (32,1.12)};
      \addlegendentry{controller}
    \end{axis}
    \begin{axis}[ll, at={(h100.south east)}, anchor=south west, xshift=6pt,
      width=0.56\columnwidth, height=4.6cm,
      xmode=log, log basis x=2, xmin=0.8, xmax=40, ymin=0.78, ymax=1.27,
      xtick={1,2,4,8,16,32}, xticklabels={1,2,4,8,16,32}, ytick={0.8,0.9,1.0,1.1,1.2}, yticklabels={},
      xlabel={requests in flight},
      title={RTX 3090},
    ]
      \addplot[argray, line width=0.4pt] coordinates {(0.8,1) (40,1)};
      \addplot[oursblue, mark=*, mark size=1.3pt] coordinates {(1,1.17) (2,1.06) (4,0.88) (8,0.82) (16,0.96)};
      \addplot[baseorange, densely dashed, mark=square*, mark size=1.2pt, mark options={solid}] coordinates {(1,0.97) (2,1.01) (4,1.00) (8,1.07) (16,1.23)};
      \addplot[black, line width=1.3pt, mark=o, mark size=2.2pt, mark options={line width=0.6pt}] coordinates {(1,1.17) (2,1.07) (4,1.01) (8,1.07) (16,1.22)};
      \node[font=\tiny,rotate=90,text=argray] at (axis cs:32,1.11) {untested};
    \end{axis}
  \end{tikzpicture}\\[-2pt]
  \pgfplotslegendfromname{loadlegend}
  \caption{\textbf{The controller switches from the pipeline to rounds as load grows.}
  Warm-stream throughput on Ouro-1.4B relative to the best of the one-, two- and four-block \lmax{} rules
  at each point (grey). Geometric means cover six tasks on the H100. On the RTX 3090, seven tasks run
  through $N=4$, six at 8 and four at 16.}
  \label{fig:load}
\end{figure}
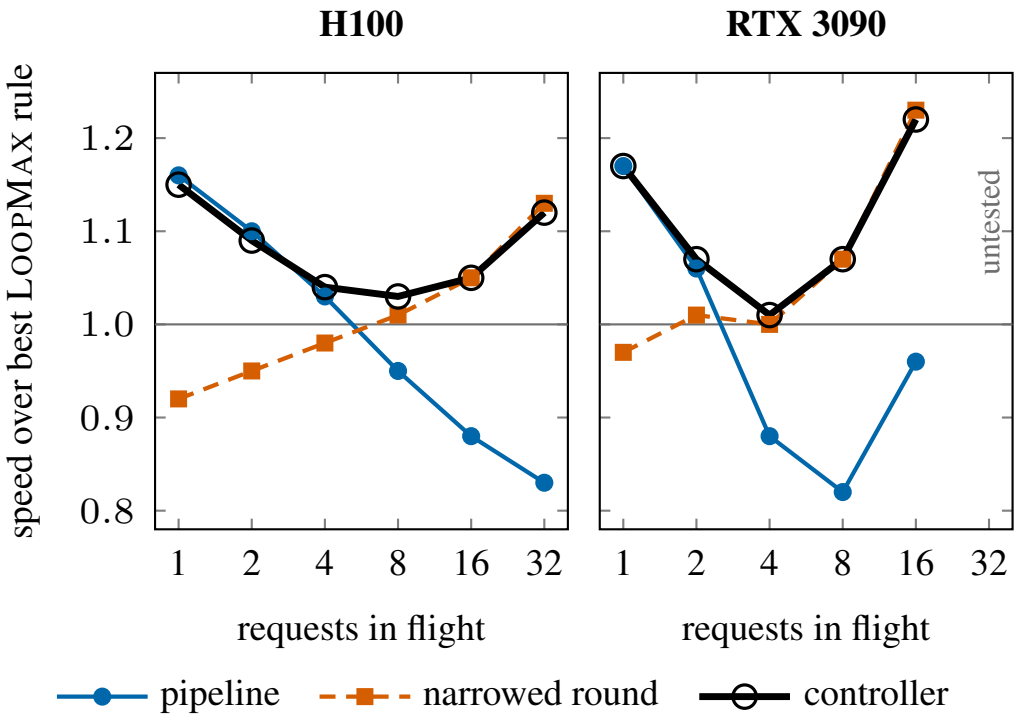

We serve up to 128 requests per task on Ouro-1.4B, keeping $N$ in flight and admitting one as another
finishes. Each request generates at most 256 tokens. We held out the request orders during development.
Before timing, the controller serves the same stream across loads and retains its counts (\cref{app:load}).

The fixed pipeline leads at low load (\cref{fig:load}). We first observe the narrowed round overtake the pipeline
at four concurrent requests on the RTX~3090 and eight on the~H100.

The crossover reflects a change in the value of filling a pass. With one request, an extra block can use
capacity left idle by a single row. At high load, pruning unlikely suffixes across requests saves more time than pipelining does.
Narrowing the verification window eliminates 10--47\% of the cells per token of the one-block round.
Even on the same device, the benefit depends on the text. With eight requests on the H100 the controller
still gains 12\% over the best \lmax{} rule on HumanEval, while BBH is at parity (\cref{tab:ctl-tasks}).

Across tasks and loads, the fixed pipeline achieves $0.983\times$ the throughput of the best \lmax{} rule
on the H100 and $0.975\times$ on the RTX 3090.
Switching schedules raises throughput above that rule by 8\% and 10\%, respectively, in geometric mean.
Controller throughput is within 1\% of the best arm in hindsight at 33 of 36 H100 points and 25 of 31 RTX 3090 points.
Starting with empty counts on longer H100 streams, the controller reaches $1.085\times$ the best rule against
$1.097\times$ for the best arm.

\paragraph{How much history is enough?} In a separate latency study on MT-Bench, the controller
underestimated how many tokens the narrowed round could commit. Its short sample gave 0.69 tokens
per request per pass, compared with 0.83 over the stream. At 16 requests it stayed on the standard
round, 16\% behind the narrowed round. Replaying the same order at six loads instead of three gave it another
chance to sample the narrowed round. It then came within 0.7\% of the best arm at 8, 16 and 32
requests (\cref{app:latency}).

For each task and load we also measure the 95th percentile of time per token across requests.
Relative to the fastest \lmax{} rule, the geometric mean over twelve points is $0.96\times$ for the
controller and $1.10\times$ for the fixed pipeline.

\subsection{Exactness and accuracy}
\label{sec:exp-exact}

\paragraph{Token agreement.} In our FP32 greedy checks on all five models, the tested schedules produced
the AR tokens. On Ouro the checks include batches of up to 16 and forced switches between controller arms.
In BF16, near-ties can resolve differently across batch shapes. On MATH-500, 216 of 500 pipeline outputs
and 211 two-block \lmax{} outputs matched the entire AR text (\cref{app:accuracy}).

\paragraph{Task quality.} With up to 2048 new tokens on Ouro-1.4B, \ours{} solved 307 MATH-500 problems
against 301 for AR. The difference was $+1.2$ percentage points (paired 95\% interval $-0.7$ to $3.1$).
On 512 CNN/DailyMail articles the ROUGE-L difference was $-0.19$ ($-0.41$ to $0.04$)
(\cref{app:cnndm}). Neither difference was statistically significant.

\paragraph{Sampling.} With shared random draws, our FP32 checks on Ouro-1.4B matched AR under both
temperature scaling and nucleus sampling (\cref{app:sampling}). Lower acceptance makes the cost of extra
cells more visible. At temperature~1 with top-$p$ 0.7, the pipeline beats the best \lmax{} rule on GSM8K
and HumanEval but trails it on MT-Bench. Without truncation the round leads on two of the three tasks.

On GSM8K, truncation raises the
ratio of pipeline to round tokens per pass from $1.16\times$ to $1.36\times$, enough to cover passes that take
about $1.3\times$ as long as a round's. Under load the controller averages $1.05\times$ the best rule with truncation and $1.02\times$ without.

\section{Conclusion}
\label{sec:conclusion}

A block drafter can start work while its prefix is still moving through a looped model. \ours{} supplies the
deepest available KV states, resolves disagreements early and reserves commitment for the final plane.
On Ouro, deciding when to trust the draft turns a slower pipeline into a faster one. Across models and loads,
the practical criterion is whether the gain in tokens committed per pass exceeds the increase in time per
pass. The controller uses this criterion to return to rounds when speculative work becomes expensive.

\clearpage
\section*{Limitations}
\paragraph{Numerical precision and sampling.} The proof assumes identical cell evaluations. Floating-point
kernels can round differently when a schedule changes the shape of a matrix product. Our BF16 quality checks
cover selected tasks on Ouro-1.4B. Sampling experiments use this model with a greedy first token and a
specified rule for ties at the nucleus boundary (\cref{app:sampling}).

\paragraph{Model and serving scope.} The schedules require per-loop KV states and benefit from accurate
early predictions. The Dory measurements cover two tasks with six prompts each. Our controller uses a
per-GPU calibration and was evaluated on Ouro-1.4B on two GPU types. The streams contain at most 512
requests with fixed concurrency on one GPU. The timings exclude prefill and queueing, so performance with
bursty arrivals, longer contexts or a distributed serving system remains open.

\section*{Ethical Considerations}
Faster decoding reduces the cost of running a language model and can expand both beneficial and harmful
uses, including the generation of misleading content at scale. Deployments require the same safeguards as
the underlying models. We use public models, drafters and benchmarks under their respective licences.

\bibliography{refs}

\appendix
\section{The schedule in pseudocode}\label{app:alg}

\begin{algorithm*}[t]
  \caption{One pass of the Ouro pipeline for a single request}
  \label{alg:pass}
  \small
  \begin{algorithmic}[1]
    \REQUIRE Chain $x_{1:n}$ with committed prefix $x_{1:c}$, last positions read $f_1\ge\dots\ge f_\R=c-1$,
      standby entries
    \STATE $u\gets f$ \hfill \COMMENT{\circnum{1} snapshot the frontiers before the pass}
    \IF{$u_1=n-1$ and a block fits the cache and the chain has yet to reach the output limit}
      \STATE schedule a main draft anchored at $(n,x_n)$ and set $I_1\gets\emptyset$
    \ELSE
      \STATE $I_1\gets [u_1+1,n]$
    \ENDIF
    \STATE $I_r\gets [u_r+1,u_{r-1}]$ for $r=2,\dots,\R$ \hfill \COMMENT{empty if the lower bound exceeds the upper}
    \STATE schedule pending standby drafts with space available
    \STATE run the target rows $I_r$ and scheduled drafts together using the deepest available KV for drafting
    \STATE attach completed standby blocks to their entries \hfill \COMMENT{\circnum{3} available for use in this pass}
    \FOR{$r=\R,\ldots,1$}
      \STATE $f_r\gets u_r+|I_r|$
      \FOR{$i$ in $I_r$ in increasing order}
        \STATE $j\gets i+1$, \quad $y\gets$ prediction of plane $r$ at $i$
        \IF{$r=\R$}
          \STATE emit $y$ and set $c\gets j$ \hfill \COMMENT{\circnum{4} in-order commit, leaving $x$ untouched until comparison}
        \ENDIF
        \IF{$j=n+1$}
          \STATE append $y$ to the chain as the next anchor
        \ELSIF{$y=x_j$}
          \STATE if $r=\R$, release any standby entry at $j$
        \ELSIF{$r=1$ and the drafter is more confident in $x_j$ than plane~1 is in $y$}
          \STATE save $(j,y)$ if a standby slot is free
        \ELSE
          \STATE keep $x_{1:j-1}$ and append $y$ \hfill \COMMENT{\circnum{2} invalidate old cells at and after $j$}
          \STATE $f_k\gets\min(f_k,j-1)$ for every plane $k$
          \STATE append the standby continuation for $(j,y)$ if ready, then release standby entries at and after $j$
          \STATE \textbf{return} \hfill \COMMENT{discard remaining readouts and the pending main draft}
        \ENDIF
      \ENDFOR
    \ENDFOR
    \STATE append the main draft's candidates if scheduled and its anchor is still the unread chain end
  \end{algorithmic}
\end{algorithm*}

\Cref{alg:pass} uses one-based positions. After prefill of a prompt of length $P$, every frontier
$f_r=P$, and $n=c=P+1$ includes the first committed token, still unread by plane~1. Thus $f_\R=c-1$
at pass boundaries. A main draft requires space for the block and a chain shorter than the output budget.
We omit padding, row width caps and termination at the requested length. Only the suffix of a draft after
its anchor is appended. When a correction selects a standby continuation, the engine retains its tokens as
guesses and recomputes all target cells from the corrected position.

\section{Tasks and decoding lengths}\label{app:tasks}
The seven tasks cover mathematical reasoning (GSM8K~\citep{gsm},
MATH-500~\citep{mathdata,mathsubset} and AIME25~\citep{aime}), code generation
(HumanEval~\citep{human} and MBPP~\citep{mbpp}), BIG-Bench Hard (BBH)~\citep{bbh}
and dialogue (MT-Bench)~\citep{mtbench}.
We use the loaders and traces of \lmax{} and \fg{}.

For Ouro we take the first 128 prompts per task in the \lmax{} evaluation order, or all prompts for
AIME25 (30) and MT-Bench (80). This gives 750 prompts per model in \cref{tab:single}. We use the
loader's templates and stop strings. For Huginn and Recurrent-Llama we use the prompt tokens of the
\fg{} traces (\cref{app:fg}). For each prompt, AR decoding determines the timing length through the first stop
string or end-of-sequence token, subject to the generation cap and a minimum of two tokens. We time
the same length for each schedule in our engine. For quality evaluation, each schedule uses its own
stopping point (\cref{app:accuracy,app:cnndm}). For Dory we retokenise the first six Recurrent-Llama
traces per task from \fg{} and use a fixed generation length (\cref{app:dory}).

\section{Decomposing pass time}\label{app:fit}
For \cref{tab:cost}, we fit elapsed decoding time by ordinary least squares without an intercept.
Let $T,D,M$ count target-only, draft-only and merged passes. Let $C$ count all processed cells including padding and draft cells, and let $C_d$ count the draft positions requested by the scheduler. We fit
\[
  \widehat{t}=aT+bD+dM+eC+gC_d .
\]
Each observation is one prompt and schedule, retaining the faster repetition. On the six tasks other
than MT-Bench (4,020 observations), the pass coefficients are 1.70, 1.47 and 2.13\,ms, respectively,
and the base cost per cell and the additional cost per draft position both round to 10.4\,$\mu$s. The fit has $R^2=0.9977$ and mean absolute relative
error 4.7\%. We divide the fitted pass and cell terms by the total number of passes for each schedule.
Their sum can differ from the measured time per pass by the residual.

We report the six-task decomposition because including MT-Bench makes the fitted draft-cell coefficient
negative. With all seven tasks (4,500 observations), $R^2$ remains high at 0.9974, but the merged-pass
coefficient rises to 2.81\,ms and $g$ falls to $-31.0\,\mu$s. The individual coefficients are sensitive to
the mix of workloads. For example, setting $d=a$ while holding the counts and other coefficients fixed gives
an estimated speedup over the measured four-block round of $1.29\times$ for six tasks and $1.52\times$ for
seven. This calculation changes only the fixed cost of a merged pass. The measured ratios in
\cref{fig:ratio} use all tasks and no fitted coefficients. The controller has its own calibration
(\cref{app:load}).

\section{Comparison with the released \lmax{} server}\label{app:e2e}
\lmax{} ships a plugin for SGLang 0.5.23 that serves Ouro with its drafters; with one running request it decodes each
verification window as one conditional CUDA graph. We ran it unmodified on the H100 of \cref{tab:single}, on the same
prompts. We requested the AR lengths from an earlier build of our engine, disabling end-of-sequence
stopping and stop strings on the server. The current engine sometimes resolves BF16 near-ties differently.
The total token counts per task differ by at most 2.6\%, except for MBPP on Ouro-1.4B (6.8\%).
Each system counts its own generated tokens and time. Restricting the comparison to prompts with matching
lengths gives $1.41\times$ and $1.55\times$ over the server, close to the full-set ratios of $1.39\times$
and $1.56\times$. The server's decoding time of
a request is its latency minus the latency of a one-token request on the same prompt sent just before it, which
estimates the decoding interval by subtracting prefill, scheduling and HTTP overhead. Every prompt ran twice and the
faster run counts, as for the engine. On 32 prompts each of GSM8K and HumanEval, SGLang's autoregressive decoding is
9--13\% slower than the engine's (137--138 against 151--155 tokens per second on Ouro-1.4B, 69--70 against 78--80 on
Ouro-2.6B). \Cref{tab:e2e} lists the results.

\begin{table*}[!t]
  \centering
  \caption{\textbf{Ouro throughput behind \cref{tab:single}}, H100, single request, tokens per second. Rule:
    the fastest \lmax{} round rule in our engine, with its window in blocks; released: \lmax{}'s SGLang server.
    Intervals are 95\% paired bootstrap intervals over prompts, keeping the rule fixed.}
  \label{tab:e2e}
  \small
  \setlength{\tabcolsep}{2.5pt}
  \begin{tabular}{llccccccc}
    \toprule
    & & AR & released & tokens / verify & rule & \ours{} & \ours{} / rule & \ours{} / released \\
    \midrule
    \multirow{7}{*}{\rotatebox{90}{Ouro-1.4B}}
    & GSM8K     & 151 & 915 & 12.1 & 1124 (2) & 1295 & 1.15 {\scriptsize [1.11, 1.20]} & 1.42 {\scriptsize [1.35, 1.48]} \\
    & MATH-500  & 143 & 771 & 9.9 & 886 (2) & 1032 & 1.17 {\scriptsize [1.14, 1.19]} & 1.34 {\scriptsize [1.29, 1.39]} \\
    & AIME25    & 151 & 769 & 9.4 & 864 (2) & 1053 & 1.22 {\scriptsize [1.17, 1.27]} & 1.37 {\scriptsize [1.29, 1.46]} \\
    & HumanEval & 154 & 1349 & 22.5 & 1547 (4) & 1935 & 1.25 {\scriptsize [1.22, 1.28]} & 1.43 {\scriptsize [1.39, 1.48]} \\
    & MBPP      & 157 & 600 & 8.3 & 832 (1) & 1008 & 1.21 {\scriptsize [1.17, 1.26]} & 1.68 {\scriptsize [1.57, 1.80]} \\
    & BBH       & 140 & 927 & 13.1 & 1054 (2) & 1206 & 1.14 {\scriptsize [1.09, 1.19]} & 1.30 {\scriptsize [1.24, 1.37]} \\
    & MT-Bench  & 154 & 408 & 4.4 & 489 (2) & 491 & 1.00 {\scriptsize [0.97, 1.04]} & 1.20 {\scriptsize [1.14, 1.27]} \\
    \midrule
    \multirow{7}{*}{\rotatebox{90}{Ouro-2.6B}}
    & GSM8K     & 78 & 472 & 13.3 & 632 (4) & 787 & 1.25 {\scriptsize [1.20, 1.29]} & 1.67 {\scriptsize [1.55, 1.81]} \\
    & MATH-500  & 74 & 412 & 10.8 & 477 (4) & 601 & 1.26 {\scriptsize [1.21, 1.30]} & 1.46 {\scriptsize [1.40, 1.52]} \\
    & AIME25    & 78 & 452 & 11.4 & 535 (4) & 691 & 1.29 {\scriptsize [1.22, 1.35]} & 1.53 {\scriptsize [1.45, 1.62]} \\
    & HumanEval & 80 & 750 & 26.7 & 892 (4) & 1161 & 1.30 {\scriptsize [1.25, 1.36]} & 1.55 {\scriptsize [1.49, 1.61]} \\
    & MBPP      & 81 & 368 & 10.4 & 511 (4) & 649 & 1.27 {\scriptsize [1.21, 1.33]} & 1.76 {\scriptsize [1.67, 1.87]} \\
    & BBH       & 73 & 528 & 15.8 & 617 (2) & 781 & 1.26 {\scriptsize [1.22, 1.31]} & 1.48 {\scriptsize [1.42, 1.54]} \\
    & MT-Bench  & 80 & 251 & 5.4 & 309 (2) & 376 & 1.22 {\scriptsize [1.18, 1.26]} & 1.50 {\scriptsize [1.44, 1.56]} \\
    \bottomrule
  \end{tabular}
\end{table*}

The rules in our engine are $1.12$--$1.39\times$ as fast as the server. Part of this is the engine's faster
autoregressive pass; MBPP, whose answers average 56 tokens, also exposes the server's fixed cost per request. The released Transformers benchmark
of \lmax{} is four to five times slower than either and is not used as a baseline.

Under load the server batches the rounds of up to 16 running requests and folds the prompts of arriving requests
into them, so its stream throughput includes prefill and the engine's does not. We therefore compare decoding alone,
on closed groups: $N$ prompts start together, and the window runs from the moment every request has its first token
to the moment the first one finishes, counted in rounds from the server's streamed output (one chunk per round; we
checked that no chunk merges two rounds). The engine times its closed batches over the same window. On the first
$8N$ prompts of four tasks (MT-Bench at $N=16$: all 80; \cref{tab:e2e-load}), the two commit the same number of tokens per round for the same
rule, and the fastest rule in our engine is $1.02$--$1.36\times$ as fast as the server at every point ($1.20\times$ in
geometric mean). These results cover closed batches. For continuous streams in \cref{sec:exp-load},
we compare schedules in our engine.

\begin{table}[!htb]
  \centering
  \caption{\textbf{The fastest \lmax{} rule in our engine over the released server under load}, H100, Ouro-1.4B,
    closed groups of $N$ requests, decoding only.}
  \label{tab:e2e-load}
  \small
  \begin{adjustbox}{max width=\linewidth}
  \begin{tabular}{lccccc}
    \toprule
    $N$ & 1 & 2 & 4 & 8 & 16 \\
    \midrule
    GSM8K     & 1.18 & 1.27 & 1.23 & 1.20 & 1.28 \\
    HumanEval & 1.36 & 1.32 & 1.26 & 1.11 & 1.21 \\
    MATH-500  & 1.12 & 1.02 & 1.26 & 1.11 & 1.05 \\
    MT-Bench  & 1.21 & 1.22 & 1.19 & 1.27 & 1.12 \\
    \bottomrule
  \end{tabular}
  \end{adjustbox}
\end{table}

\section{Released pipelined decoders}\label{app:ext}
CopyLoop and LoopSpec release SGLang-based servers that serve Ouro. We ran both unmodified, in their own software
environments, on the H100 of \cref{tab:single}: CopyLoop with its released preset for each model, and LoopSpec with one
proposal (from the first loop) and with two (from the first and second loops), the two settings its documentation
gives for Ouro. Requests carry the prompts of \cref{tab:single} and use the earlier engine's length targets, with
end-of-sequence ignored, as for the \lmax{} server (\cref{app:e2e}). The time of a request is the decoding time the
server reports for it, from its first token to its last, which is the interval the engine times; every prompt ran
twice and the faster run counts. On the first 32 prompts of each task, the servers' autoregressive decoding reaches
107--131 (CopyLoop) and 110--138 (LoopSpec) tokens per second on Ouro-1.4B, against 140--157 for the engine, and 55--67
and 56--70 on Ouro-2.6B, against 73--82. Dividing each system's speed by its own autoregressive speed, \ours{} leads
CopyLoop by $2.0\times$ and $2.2\times$ and the faster LoopSpec setting by $2.4\times$ and $2.8\times$ in geometric mean on the two models.

LoopAhead~\citep{loopahead} releases its own engine and its trained heads for both models. We ran the evaluation
class of its release unmodified, in its software environment on the same H100, with the released head, candidate
vocabulary and schedule, on the same prompts, using the same requested lengths. Its decoder always stops
at an end-of-sequence token, which ended 21 of the 750 outputs early on Ouro-1.4B and 16 on Ouro-2.6B; its throughput
counts the tokens it produced. The time is the decoding time it records, which excludes prefill, and every prompt
ran twice. Its attention kernel works on a key-value store of fixed capacity per task and slows as the capacity
grows; we set each capacity to the smallest multiple of 256 positions that holds the task's longest prompt and
output, below the capacities of its release. On the first 32 prompts of each task its output equals that of its own
autoregressive decoding token for token, and that decoding reaches 101--104 tokens per second on Ouro-1.4B and
51--53 on Ouro-2.6B. Divided by this speed, \ours{} leads LoopAhead by $2.0\times$ and $2.1\times$. \Cref{tab:ext} lists the results.

\begin{table*}[!t]
  \centering
  \caption{\textbf{Released pipelined decoders}, H100, single request, tokens per second, with the
    tokens committed per pass (one batched pass of the looped block) in parentheses. LoopSpec-1 and LoopSpec-2: one
    and two proposals per position. LoopAhead drafts with a trained head; the other three are training-free. The
    ratio is over the fastest of the four on each task, with a 95\% paired bootstrap interval over prompts.}
  \label{tab:ext}
  \small
  \setlength{\tabcolsep}{2.5pt}
  \begin{tabular}{llcccccc}
    \toprule
    & & CopyLoop & LoopSpec-1 & LoopSpec-2 & LoopAhead & \ours{} & \ours{} / fastest \\
    \midrule
    \multirow{7}{*}{\rotatebox{90}{Ouro-1.4B}}
    & GSM8K     & 442 {\scriptsize (1.26)} & 349 {\scriptsize (0.81)} & 372 {\scriptsize (0.88)} & 393 {\scriptsize (1.43)} & 1295 & 2.93 {\scriptsize [2.78, 3.08]} \\
    & MATH-500  & 360 {\scriptsize (1.24)} & 311 {\scriptsize (0.79)} & 337 {\scriptsize (0.87)} & 350 {\scriptsize (1.45)} & 1032 & 2.87 {\scriptsize [2.75, 2.98]} \\
    & AIME25    & 412 {\scriptsize (1.16)} & 334 {\scriptsize (0.77)} & 398 {\scriptsize (0.87)} & 341 {\scriptsize (1.24)} & 1053 & 2.56 {\scriptsize [2.41, 2.72]} \\
    & HumanEval & 805 {\scriptsize (2.25)} & 406 {\scriptsize (0.92)} & 452 {\scriptsize (0.95)} & 416 {\scriptsize (1.48)} & 1935 & 2.40 {\scriptsize [2.30, 2.50]} \\
    & MBPP      & 388 {\scriptsize (0.93)} & 358 {\scriptsize (0.77)} & 423 {\scriptsize (0.85)} & 412 {\scriptsize (1.35)} & 1008 & 2.39 {\scriptsize [2.25, 2.53]} \\
    & BBH       & 432 {\scriptsize (1.67)} & 303 {\scriptsize (0.80)} & 350 {\scriptsize (0.88)} & 393 {\scriptsize (1.72)} & 1206 & 2.79 {\scriptsize [2.64, 2.96]} \\
    & MT-Bench  & 266 {\scriptsize (0.67)} & 263 {\scriptsize (0.58)} & 338 {\scriptsize (0.70)} & 247 {\scriptsize (0.81)} & 491 & 1.45 {\scriptsize [1.36, 1.56]} \\
    \midrule
    \multirow{7}{*}{\rotatebox{90}{Ouro-2.6B}}
    & GSM8K     & 260 {\scriptsize (1.36)} & 211 {\scriptsize (0.85)} & 206 {\scriptsize (0.92)} & 232 {\scriptsize (1.50)} & 787 & 3.03 {\scriptsize [2.87, 3.18]} \\
    & MATH-500  & 213 {\scriptsize (1.34)} & 185 {\scriptsize (0.83)} & 184 {\scriptsize (0.90)} & 208 {\scriptsize (1.53)} & 601 & 2.82 {\scriptsize [2.70, 2.94]} \\
    & AIME25    & 250 {\scriptsize (1.29)} & 207 {\scriptsize (0.83)} & 206 {\scriptsize (0.90)} & 213 {\scriptsize (1.37)} & 691 & 2.76 {\scriptsize [2.60, 2.91]} \\
    & HumanEval & 443 {\scriptsize (2.27)} & 239 {\scriptsize (0.93)} & 224 {\scriptsize (0.96)} & 252 {\scriptsize (1.57)} & 1161 & 2.62 {\scriptsize [2.53, 2.70]} \\
    & MBPP      & 234 {\scriptsize (1.03)} & 223 {\scriptsize (0.82)} & 215 {\scriptsize (0.87)} & 256 {\scriptsize (1.49)} & 649 & 2.53 {\scriptsize [2.40, 2.66]} \\
    & BBH       & 258 {\scriptsize (1.90)} & 181 {\scriptsize (0.85)} & 179 {\scriptsize (0.91)} & 243 {\scriptsize (1.90)} & 781 & 3.03 {\scriptsize [2.88, 3.19]} \\
    & MT-Bench  & 186 {\scriptsize (0.86)} & 184 {\scriptsize (0.70)} & 190 {\scriptsize (0.80)} & 168 {\scriptsize (0.99)} & 376 & 1.97 {\scriptsize [1.82, 2.19]} \\
    \bottomrule
  \end{tabular}
\end{table*}

CopyLoop's tokens per pass follow how much of the output repeats its context: 2.3 on HumanEval, whose completions
reuse the given signature and docstring, and about one on MBPP and below one on MT-Bench, where it is slower than
LoopSpec-2 on both models. The released drafters of \lmax{} are accepted less often on MT-Bench too, and \ours{} has
its smallest lead there. A second proposal raises LoopSpec's tokens per pass by 0.03--0.12, but on
Ouro-2.6B it costs more time than it saves on every task except MT-Bench. LoopAhead commits more tokens per pass than
CopyLoop on every task except HumanEval (as many on BBH with Ouro-2.6B), but its passes take longer (3.6\,ms
against 2.9\,ms on GSM8K with Ouro-1.4B), and it is the fastest of the four only on MBPP with Ouro-2.6B.

\section{Huginn and Recurrent-Llama against \fg{}}\label{app:fg}
\Cref{tab:fg} gives the per-task throughput behind the \fg{} comparison in \cref{sec:exp-single}. The prompts are
those of \fg{}'s release, which covers five of the seven tasks: all 100 prompts of GSM8K and of MATH-500 and the
first 128 of HumanEval, MBPP and BBH. All systems decode the same prompts in the same process on the H100. Our engine records one timed run after warm-up per prompt and schedule. We use the released elastic mode with a budget of 24 passes. Each system counts its own output tokens. The gain over elastic drafting is smallest on
BBH, the task on which elastic drafting gains the most over \fg{}'s one-block mode ($1.6\times$ on Huginn and
$1.8\times$ on Recurrent-Llama).

\begin{table*}[!t]
  \centering
  \caption{\textbf{Huginn and Recurrent-Llama against \fg{}}, H100, single request, tokens per second (at most 192
  new tokens on Huginn, 512 on Recurrent-Llama). \fg{} runs in its released engine; the synchronous round and \ours{}
  use the same released drafters in our engine. Autoregressive: our engine\,/\,\fg{}'s. Speedups are over elastic
  drafting, with 95\% intervals.}
  \label{tab:fg}
  \small
  \begin{tabular}{llccccc}
    \toprule
    & & GSM8K & MATH-500 & HumanEval & MBPP & BBH \\
    \midrule
    \multirow{7}{*}{\rotatebox{90}{Huginn-0125}}
    & Autoregressive        & 24.6\,/\,24.2 & 23.6\,/\,23.6 & 24.3\,/\,23.9 & 24.5\,/\,24.1 & 23.0\,/\,23.2 \\
    & \fg{}, 1 block        & 97.2 & 101.8 & 106.1 & 88.5 & 77.9 \\
    & \fg{}, elastic        & 102.3 & 106.9 & 135.2 & 118.7 & 124.5 \\
    & synchronous round     & 106.6 & 107.4 & 114.4 & 97.0 & 81.4 \\
    & \ours{}\oursmark      & \textbf{146.7} & \textbf{156.2} & \textbf{275.6} & \textbf{211.0} & \textbf{173.7} \\
    & speedup               & 1.43 & 1.46 & 2.04 & 1.78 & 1.40 \\
    & \quad 95\% interval   & {\scriptsize [1.37, 1.50]} & {\scriptsize [1.40, 1.53]} & {\scriptsize [2.00, 2.08]} & {\scriptsize [1.71, 1.85]} & {\scriptsize [1.36, 1.43]} \\
    \midrule
    \multirow{7}{*}{\rotatebox{90}{Recurrent-Llama}}
    & Autoregressive        & 55.7\,/\,64.4 & 54.4\,/\,64.4 & 55.6\,/\,64.7 & 56.9\,/\,66.0 & 52.5\,/\,63.6 \\
    & \fg{}, 1 block        & 295.1 & 314.4 & 315.1 & 265.0 & 260.9 \\
    & \fg{}, elastic        & 381.7 & 438.3 & 481.8 & 434.4 & 471.9 \\
    & synchronous round     & 244.6 & 253.7 & 268.4 & 225.2 & 209.2 \\
    & \ours{}\oursmark      & \textbf{506.1} & \textbf{576.9} & \textbf{660.7} & \textbf{526.0} & \textbf{497.6} \\
    & speedup               & 1.33 & 1.32 & 1.37 & 1.21 & 1.05 \\
    & \quad 95\% interval   & {\scriptsize [1.25, 1.41]} & {\scriptsize [1.26, 1.37]} & {\scriptsize [1.29, 1.44]} & {\scriptsize [1.13, 1.29]} & {\scriptsize [1.03, 1.08]} \\
    \bottomrule
  \end{tabular}
\end{table*}

\section{Dory against vLLM}\label{app:dory}
Dory-4B has no released drafter, but it is trained to run with one to four loops, so the readout after its first
loop is a trained exit. The pipeline uses that readout as the guess for the next token and drafts nothing
(\cref{sec:cost}). \Cref{tab:dory} compares it with vLLM's native implementation of the model on the same RTX 3090 and
requests (six prompts per task, 128 new tokens). We use per-loop KV caches. AR throughput in our engine agrees with vLLM's to within 2\% in both settings. With four loops the pipeline commits a token every 1.08--1.10 passes,
and it is $1.34\times$ faster than autoregressive decoding with two loops.

\begin{table}[!htb]
  \centering
  \caption{\textbf{Dory-4B against vLLM}, RTX 3090, BF16, tokens per second on GSM8K\,/\,HumanEval. Three requests:
  closed batches of three. Speedups are over vLLM.}
  \label{tab:dory}
  \footnotesize
  \setlength{\tabcolsep}{2.5pt}
\begin{adjustbox}{max width=\linewidth}
  \begin{tabular}{llcccc}
    \toprule
    loops & requests & vLLM & ours, AR & \shortstack{\ours{}\\(ours)} & speedup \\
    \midrule
    2 & 1 & 54.6\,/\,54.5 & 55.2\,/\,55.0 & \textbf{79.4\,/\,80.4} & 1.45\,/\,1.48 \\
    2 & 3 & 161.1\,/\,160.5 & 160.2\,/\,159.5 & \textbf{225.6\,/\,224.8} & 1.40\,/\,1.40 \\
    4 & 1 & 32.4\,/\,32.4 & 32.7\,/\,32.8 & \textbf{74.0\,/\,75.0} & 2.28\,/\,2.31 \\
    4 & 3 & 95.8\,/\,95.3 & 94.7\,/\,94.8 & \textbf{200.6\,/\,204.1} & 2.09\,/\,2.14 \\
    \bottomrule
  \end{tabular}
\end{adjustbox}
\end{table}

\section{Component ablation per task}\label{app:abl}
\Cref{tab:abl-full} expands \cref{tab:abl}. The four pipeline variants and the four-block \lmax{} rule ran in the
same jobs, twice, on the prompts of \cref{tab:single}; for each prompt and schedule the faster run counts. The bare
pipeline is faster than the round only on HumanEval, where the drafter is accepted most often (the four-block rule
is $10.1\times$ faster than autoregressive decoding there, against $3.2$--$7.5\times$ on the other tasks), so the late
resolution of wrong tokens costs least.
The last column compares the full method with the step before it; its interval excludes one on every task but BBH.

\begin{table*}[!t]
  \centering
  \caption{\textbf{Component ablation per task}, Ouro-1.4B, H100, single request. Columns 3--6 give speedup over the
  four-block \lmax{} rule, whose speed is given in tokens per second; last column: the full method over the variant
  without standby blocks. 95\% paired bootstrap intervals over prompts.}
  \label{tab:abl-full}
  \scriptsize
  \setlength{\tabcolsep}{2pt}
  \begin{tabular}{lcccccc}
    \toprule
    & 4 blocks & pipeline only & + intermediate & + gate & + standby\oursmark & standby / gate \\
    \midrule
    GSM8K     & 1122 & 0.83 [0.80, 0.86] & 0.97 [0.93, 1.01] & 1.13 [1.10, 1.16] & 1.16 [1.12, 1.20] & 1.03 [1.01, 1.05] \\
    MATH-500  & 889  & 0.87 [0.84, 0.90] & 0.99 [0.96, 1.02] & 1.12 [1.10, 1.15] & 1.17 [1.13, 1.20] & 1.04 [1.02, 1.06] \\
    AIME25    & 858  & 0.87 [0.81, 0.92] & 1.00 [0.94, 1.07] & 1.15 [1.06, 1.23] & 1.23 [1.18, 1.29] & 1.07 [1.01, 1.15] \\
    HumanEval & 1552 & 1.04 [1.01, 1.08] & 1.14 [1.11, 1.18] & 1.23 [1.20, 1.26] & 1.25 [1.22, 1.29] & 1.02 [1.01, 1.03] \\
    MBPP      & 820  & 0.95 [0.90, 1.00] & 1.07 [1.02, 1.12] & 1.19 [1.15, 1.23] & 1.24 [1.19, 1.28] & 1.04 [1.02, 1.06] \\
    BBH       & 1054 & 0.78 [0.74, 0.81] & 0.92 [0.88, 0.96] & 1.13 [1.09, 1.18] & 1.15 [1.10, 1.20] & 1.01 [1.00, 1.02] \\
    MT-Bench  & 488  & 0.71 [0.69, 0.73] & 0.83 [0.81, 0.86] & 0.98 [0.95, 1.01] & 1.01 [0.98, 1.04] & 1.03 [1.00, 1.07] \\
    \midrule
    geo.\ mean &     & 0.86 & 0.98 & 1.13 & 1.17 & 1.03 \\
    \bottomrule
  \end{tabular}
\end{table*}

\section{The controller under load, per task}\label{app:load}

\Cref{tab:controller} lists the points of \cref{fig:load}, and \cref{tab:ctl-tasks} gives the controller on each task. On the RTX 3090 the KV cache
of long prompts limits the load to four requests on BBH and eight on MATH-500; AIME25 has only 30 prompts, which we
serve with at most eight in flight.

\begin{table}[!htb]
  \centering
  \caption{\textbf{The controller on each task}, tokens per second over the fastest \lmax{} rule, Ouro-1.4B, stream
  of 128 requests with $N$ in flight (all 30 of AIME25, all 80 of MT-Bench). --: $N$ requests do not fit on this
  GPU, or not run.}
  \label{tab:ctl-tasks}
  \footnotesize
  \setlength{\tabcolsep}{3.5pt}
  \begin{adjustbox}{max width=\linewidth}
  \begin{tabular}{lcccccc}
    \toprule
    $N$ & 1 & 2 & 4 & 8 & 16 & 32 \\
    \midrule
    \multicolumn{7}{l}{\emph{H100}} \\
    GSM8K & 1.16 & 1.06 & 1.01 & 1.01 & 1.01 & 1.08 \\
MATH-500 & 1.12 & 1.06 & 0.99 & 1.02 & 1.04 & 1.12 \\
HumanEval & 1.26 & 1.30 & 1.24 & 1.12 & 1.00 & 1.04 \\
MBPP & 1.21 & 1.09 & 1.00 & 1.02 & 1.06 & 1.17 \\
BBH & 1.15 & 1.08 & 1.00 & 1.00 & 1.00 & 1.03 \\
MT-Bench & 1.00 & 1.00 & 1.00 & 1.05 & 1.18 & 1.32 \\
    \midrule
    \multicolumn{7}{l}{\emph{RTX 3090}} \\
    GSM8K & 1.17 & 1.01 & 1.00 & 1.00 & 1.11 & -- \\
MATH-500 & 1.14 & 1.00 & 1.00 & 1.04 & -- & -- \\
AIME25 & 1.20 & 1.08 & 1.01 & 1.08 & -- & -- \\
HumanEval & 1.25 & 1.25 & 1.05 & 0.99 & 1.02 & -- \\
MBPP & 1.22 & 1.08 & 0.97 & 1.08 & 1.34 & -- \\
BBH & 1.15 & 1.01 & 1.00 & -- & -- & -- \\
MT-Bench & 1.07 & 1.06 & 1.04 & 1.26 & 1.48 & -- \\
    \bottomrule
  \end{tabular}
  \end{adjustbox}
\end{table}

\begin{table}[!htb]
  \centering
  \caption{\textbf{Controller throughput after warming up on each stream} (the points of
  \cref{fig:load}). Tokens per second over the fastest \lmax{} rule (from four requests on mostly the one-block
  round), geometric mean over six tasks on the H100 and seven on the RTX 3090, fewer where $N$ requests do not fit.}
  \label{tab:controller}
  \footnotesize
  \setlength{\tabcolsep}{3.5pt}
\begin{adjustbox}{max width=\linewidth}
  \begin{tabular}{lcccccc}
    \toprule
    $N$ & 1 & 2 & 4 & 8 & 16 & 32 \\
    \midrule
    \multicolumn{7}{l}{\emph{H100}} \\
    controller\oursmark & 1.15 & 1.09 & 1.04 & 1.03 & 1.05 & 1.12 \\
pipeline\oursmark & 1.16 & 1.10 & 1.03 & 0.95 & 0.88 & 0.83 \\
narrowed round\oursmark & 0.92 & 0.95 & 0.98 & 1.01 & 1.05 & 1.13 \\
best arm in hindsight & 1.16 & 1.10 & 1.04 & 1.04 & 1.05 & 1.13 \\
    \midrule
    \multicolumn{7}{l}{\emph{RTX 3090}} \\
    controller\oursmark & 1.17 & 1.07 & 1.01 & 1.07 & 1.22 & -- \\
pipeline\oursmark & 1.17 & 1.06 & 0.88 & 0.82 & 0.96 & -- \\
narrowed round\oursmark & 0.97 & 1.01 & 1.00 & 1.07 & 1.23 & -- \\
best arm in hindsight & 1.17 & 1.08 & 1.02 & 1.07 & 1.23 & -- \\
    \bottomrule
  \end{tabular}
\end{adjustbox}
\end{table}

\paragraph{Protocol.} Each task starts with an empty controller record. At each load we warm up each arm, then let the
controller serve the same stream once. In a second sweep we warm up and time each schedule, retaining the
controller's record across loads. The order is fixed within a task and GPU. For each schedule, task and load
we retain the faster whole stream of two repetitions. The reference is the fastest of the one-, two- and
four-block rules. The best arm in hindsight is the fastest of the pipeline and the two single-block arms,
including the narrowed variant.

\paragraph{Calibration.} The controller's
cost model is fitted once per GPU on 20 synthetic pass compositions ($R^2 = 0.998$ on the H100, $0.997$ on the RTX
3090). The model is piecewise linear in the cells of a pass, about twice as steep above a knee where the pass stops
being bound by reading weights (233 cells on the H100, 61 on the RTX 3090), and adds terms for the rows of the pass,
their KV length and a carried draft. Each arm adds a residual, mostly host work, kept per load.

\paragraph{Summary.} On the H100 the controller is $1.079\times$ the best \lmax{} rule in geometric mean over 36
points (task and load), against $1.084\times$ for the best arm in hindsight; on the RTX 3090 it is $1.096\times$
against $1.101\times$ over 31 points. It is never below $0.99\times$ and $0.97\times$, and within 1\% of the best arm
at 33 and 25 points. Choosing by the measured speed of trial stretches instead gives $1.067\times$ and
$1.085\times$, with worst points of $0.968\times$ and $0.926\times$. Starting from an empty record, on streams of 512
requests with 16 and 32 in flight (four tasks, H100), the controller is $1.085\times$, against $1.095\times$ with its
record kept and $1.097\times$ for the best arm in hindsight, and never below $1.00\times$.

\paragraph{Settings.} For each tentative position we estimate the probability of agreement with the final
token conditional on the prefix being correct. We start from the draft probability and update it from
the first plane's readout using empirical correctness rates by confidence bin and outcome (agreement or correction) on the FP32 diagnostic
traces of \cref{sec:exp-abl}. Multiplying these estimates in order gives the estimated survival probability
of the prefix. The narrowed round keeps the longest prefix with probability at least 0.1, with a minimum of
one position. Arms that are not running are counted on stretches of at least 384 request-passes; a round leaves no
token in flight, so a stretch of one round alternates with the other round, round by round, on the same text. Counts
are pooled over loads with a half-life of 16{,}000 request-passes. The residual of
an arm is kept per load; at a load it has not served, the controller uses the residual of the nearest load. With at
most four requests, an arm counted on fewer than 1{,}536 request-passes and predicted within 25\% of the running arm
gets further stretches at doubling gaps. An arm last counted more than 8{,}000 passes ago and predicted within 10\%
of the running arm is counted again. Within a load, two policy switches are at least 256 passes apart.

\paragraph{Counts across loads.} The controller pools each arm's counts over loads (\circnum{5} in
\cref{sec:method}). \Cref{tab:tpr-load} shows that this is safe for the rounds and slightly optimistic for the
pipeline. From 1 to 32 requests, each round commits the same number of tokens per request and pass to within 3\% on
five of the six tasks. On MT-Bench both rounds move by 8\%, and they move together. The pipeline's count falls by
3--5\% from two to four requests on every task, because standby blocks stop once more than two requests share a pass
(\circnum{3}); over all loads it spreads by 3--11\%. Pooled counts therefore overrate the pipeline by a few percent
at higher loads. This matters only where the pipeline and a round are within a few percent of each other.

\paragraph{The controller's largest misses.} On the H100 the controller loses most on MT-Bench with one request,
the first load of the session, where no counts have been pooled yet. Its first stretch of the pipeline covered
2{,}690 request-passes and counted 10\% fewer tokens per pass than the whole stream; the controller settled on the
one-block round, 3.6\% behind the pipeline. Every other point on the H100 is within 1.2\% of the best arm. On the
RTX 3090 the largest misses are 2.6\% (MBPP, four requests) and 1.1--1.7\% at two requests on four tasks. A larger
miss, in a session with three loads, is in \cref{app:latency}.

\paragraph{Standby blocks under load.} A standby block saves 0.11--0.38 passes of its request on the seven tasks
(median 0.2), measured as the tokens per request and pass that the pipeline loses from two to four requests,
divided by the standby blocks it no longer drafts. That saving is worth a fifth of a pass divided by $N$. In the H100 calibration, adding a block of $\blk$ draft cells to a pass costs 7--13\,$\mu$s a cell
at every load, rising with the KV length, close to what cells added to the first plane cost (4.7--7.2\,$\mu$s); a
block thus costs 0.11--0.21\,ms, which pays at one and two requests and no longer at four. The fitted cost model,
whose slope below the knee is 1.9\,$\mu$s a cell, underprices such additions. Drafting standbys whenever it priced
their cells below the saving made the pipeline slower by 3\% at four requests and 7.5\% at eight (geometric mean
over six tasks), with 1--6\% more tokens per request and pass but 3--15\% longer passes; at two requests it drafted
the same blocks. We therefore keep the limit of two requests.

\begin{table*}[!t]
  \centering
  \caption{\textbf{Tokens committed per request and pass} by each arm of the controller with $N$ requests in flight,
  Ouro-1.4B, H100, stream of 128 requests (\cref{sec:exp-load}). Decoding is deterministic, so these counts do not
  depend on the timing. Last column: spread over loads, maximum over minimum minus one.}
  \label{tab:tpr-load}
  \footnotesize
  \setlength{\tabcolsep}{4pt}
  \begin{tabular}{llccccccc}
    \toprule
    & $N$ & 1 & 2 & 4 & 8 & 16 & 32 & spread \\
    \midrule
    GSM8K & pipeline\oursmark & 2.83 & 2.79 & 2.64 & 2.68 & 2.69 & 2.64 & 7\% \\
 & narrowed round\oursmark & 1.83 & 1.83 & 1.83 & 1.83 & 1.82 & 1.80 & 2\% \\
 & one-block round & 1.88 & 1.88 & 1.89 & 1.89 & 1.87 & 1.85 & 2\% \\
\addlinespace
MATH-500 & pipeline\oursmark & 2.22 & 2.22 & 2.14 & 2.16 & 2.18 & 2.17 & 4\% \\
 & narrowed round\oursmark & 1.47 & 1.47 & 1.45 & 1.47 & 1.47 & 1.46 & 1\% \\
 & one-block round & 1.52 & 1.51 & 1.50 & 1.52 & 1.51 & 1.51 & 1\% \\
\addlinespace
HumanEval & pipeline\oursmark & 4.50 & 4.53 & 4.34 & 4.41 & 4.44 & 4.47 & 4\% \\
 & narrowed round\oursmark & 2.32 & 2.32 & 2.34 & 2.33 & 2.34 & 2.37 & 2\% \\
 & one-block round & 2.34 & 2.34 & 2.35 & 2.36 & 2.36 & 2.39 & 2\% \\
\addlinespace
MBPP & pipeline\oursmark & 2.13 & 2.12 & 2.02 & 2.03 & 1.96 & 1.93 & 11\% \\
 & narrowed round\oursmark & 1.40 & 1.38 & 1.40 & 1.39 & 1.36 & 1.37 & 3\% \\
 & one-block round & 1.43 & 1.44 & 1.43 & 1.42 & 1.39 & 1.39 & 3\% \\
\addlinespace
BBH & pipeline\oursmark & 3.03 & 3.05 & 2.96 & 2.96 & 2.99 & 3.03 & 3\% \\
 & narrowed round\oursmark & 1.91 & 1.93 & 1.92 & 1.93 & 1.94 & 1.96 & 2\% \\
 & one-block round & 2.01 & 2.01 & 1.99 & 2.01 & 2.02 & 2.04 & 2\% \\
\addlinespace
MT-Bench & pipeline\oursmark & 1.15 & 1.17 & 1.11 & 1.14 & 1.15 & 1.22 & 10\% \\
 & narrowed round\oursmark & 0.83 & 0.85 & 0.84 & 0.86 & 0.86 & 0.89 & 8\% \\
 & one-block round & 0.87 & 0.86 & 0.86 & 0.88 & 0.88 & 0.93 & 8\% \\
    \bottomrule
  \end{tabular}
\end{table*}

\section{Timing protocol and spread between repetitions}\label{app:timing}
The main Ouro tables use two repetitions on a dedicated H100. Mean pass times agree to within
0.2\% on Ouro-1.4B and 0.7\% on Ouro-2.6B, and the repetitions commit the same tokens in the same
passes. We take the faster time for each prompt and schedule. The standard errors in \cref{tab:single}
come from 2,000 draws that resample the prompts of each task, with the same draws for every method and for AR,
keeping the per-task choice of reference rule fixed.

\Cref{tab:timing} explains the choice of estimator. In an earlier kernel build on a shared node we ran
three independent sets of jobs on the same H100. We show the four tasks with the largest timing differences.
On GSM8K, MATH-500 and HumanEval the repetitions agree within 0.1\%.

\begin{table*}[!t]
  \centering
  \caption{\textbf{Time per pass (ms) in three repetitions}, Ouro-1.4B, H100, single request. The last row is the
  speedup of \ours{} over the one-block \lmax{} rule within each repetition.}
  \label{tab:timing}
  \small
  \begin{tabular}{lcccc}
    \toprule
    & AIME25 & MBPP & BBH & MT-Bench \\
    \midrule
    \lmax{}, one block & 2.136 / 2.120 / 2.038 & 2.088 / 2.086 / 1.984 & 2.197 / 2.332 / 2.197 & 2.120 / 2.036 / 2.010 \\
    \ours{}\oursmark   & 2.655 / 2.651 / 2.640 & 2.487 / 2.571 / 2.466 & 2.858 / 2.965 / 2.853 & 2.622 / 2.627 / 2.603 \\
    autoregressive     & 1.808 / 1.809 / 1.818 & 1.758 / 1.756 / 1.758 & 1.945 / 1.943 / 1.940 & 1.780 / 1.791 / 1.780 \\
    \midrule
    speedup            & 1.22 / 1.21 / 1.17 & 1.28 / 1.24 / 1.23 & 1.15 / 1.18 / 1.16 & 1.08 / 1.03 / 1.03 \\
    \bottomrule
  \end{tabular}
\end{table*}

In the slow windows, the passes of the round rules take 4--6\% longer, those of the pipeline 0--4\% longer, and
autoregressive passes at most 0.6\% longer. All four round rules slow down by the same amount within a repetition, consistent with a transient slowdown on the node. The measured speedup can rise by up to five percentage
points. Taking the fastest time per prompt and schedule in this diagnostic gives speedups within one
percentage point of the lowest per-repetition value.

\section{Exactness}\label{app:exact}
We use a common readout rule $\rho_{i+1}$ for AR decoding and verification. Write $h_{i,r}$ for the target
state at position $i$ after plane $r$, including the KV entries needed by later positions. It depends on
the token at $i$, the preceding plane and the relevant earlier positions. Given a fixed prompt, AR
decoding sets $y_{i+1}=\rho_{i+1}(h_{i,\R})$. The readout is deterministic given its inputs, including
any position-specific randomness (\cref{app:sampling}).

The engine maintains two invariants.

\paragraph{I1. Valid target states.} Every retained target cell depends on the current prefix. Replacing
a token at $j$ invalidates cells from $j$ onward and cancels pending readouts on that suffix. A standby
block contributes candidate tokens only. Beyond the final plane's causal row, only the drafter reads
the mixed-depth cache entries.

\paragraph{I2. Ordered commitment.} Token $i+1$ is committed only when positions through $i$ are committed
and the last plane has read $i$. The engine emits the last plane's prediction even on a mismatch.

\paragraph{Proposition.} \emph{Under I1 and I2, if each target cell evaluates the same function of its
inputs as in AR decoding, the committed prefix equals the AR prefix for any proposals, intermediate
corrections and schedule switches.}

\paragraph{Proof.} Prefill gives both decoders the same initial state and first token. Suppose the
committed prefix through $i$ equals the AR prefix. By I1, all retained cells through $i$ use those
same tokens. Induct over positions in increasing order and, within a position, over planes. Each cell
has the same inputs as in AR decoding, hence the same state. This includes $h_{i,\R}$ at the moment
of commitment. By I2, the next output is $\rho_{i+1}(h_{i,\R})=y_{i+1}$. Switching schedules preserves
both invariants because the engine drains pending rows under the same commit rule. \hfill$\square$

\paragraph{Sampling.} After the greedy first token, each position uses a shared vector of noise. Fixing
these vectors gives the same sequence as AR with the same sampling protocol. With independent standard
Gumbel draws per position and vocabulary entry, the maximum of the perturbed logits samples the
temperature-scaled distribution, renormalised over the nucleus if used. We implement the shared draws
by hashing the request seed, position and vocabulary entry. The proposition holds in exact arithmetic.
We check FP32 agreement empirically (\cref{sec:exp-exact}) and quantify BF16 differences below.

\section{Accuracy under BF16}\label{app:accuracy}
\Cref{tab:accuracy} lists task accuracy for Ouro-1.4B in BF16 on the H100 and engine build of the timing tables, one request at a time, with greedy
decoding and up to 2048 new tokens. Each decoder runs to its own end-of-sequence token, so a decoder whose text has
moved away from the autoregressive one is scored on its own answer. The answer is the last boxed expression, or,
where the model follows the few-shot format instead, the answer sentence of that format.

\begin{table}[!htb]
  \centering
  \caption{\textbf{Accuracy in BF16, Ouro-1.4B.} ``Same text'' counts the problems on which the decoder's output is
  identical to the autoregressive output. Intervals are paired 95\% normal intervals of the difference to
  autoregressive decoding.}
  \label{tab:accuracy}
  \small
  \setlength{\tabcolsep}{3pt}
  \begin{adjustbox}{max width=\linewidth}
  \begin{tabular}{llccc}
    \toprule
    & & AR & \shortstack{\lmax{}\\(2 blocks)} & \shortstack{\ours{}\\(ours)} \\
    \midrule
    \multirow{4}{*}{MATH-500} & solved (of 500) & 301 & 303 & 307 \\
    & difference (points) & --- & $+0.4$ {\scriptsize [$-1.8$, $2.6$]} & $+1.2$ {\scriptsize [$-0.7$, $3.1$]} \\
    & lost\,/\,gained & --- & 15\,/\,17 & 9\,/\,15 \\
    & same text & 500 & 211 & 216 \\
    \midrule
    \multirow{2}{*}{AIME25} & solved (of 30) & 3 & 3 & 3 \\
    & same text & 30 & 6 & 4 \\
    \bottomrule
  \end{tabular}
  \end{adjustbox}
\end{table}

Fewer than half of the outputs match the autoregressive text, for the round rule as for the pipeline, and the two
speculative decoders match each other on only 212 of the 500 problems. This pattern is consistent with finite-precision arithmetic. A verification pass multiplies a block of cells where autoregressive decoding multiplies one, the products are
rounded differently, and a near-tie between the two most likely tokens can fall the other way. The median first
divergence lies 30\% of the way into the output for both decoders. The paired intervals in \cref{tab:accuracy} include zero for both decoders. In the FP32 checks we
observed no token differences.

\section{Sampling}\label{app:sampling}
Under sampling, a readout returns $\arg\max_v (\ell_v / T + g_v)$ for logits $\ell$, temperature $T$ and Gumbel noise
$g$. The noise of vocabulary entry $v$ is a hash of $v$ and of a stream that the request's seed and the predicted
position determine, so every plane, the drafter and autoregressive sampling draw the same noise for a position. The
confidence gate uses the probabilities at temperature $T$. The first token of a request, read at the end of the
prompt, is taken greedily in every schedule.

\paragraph{Nucleus.} Under top-$p$ the maximum is taken over the nucleus of the readout's own distribution: the
entries whose log-probability lies within $\delta$ of the largest, where $\delta$ is the smallest multiple of
$2^{-16}$ nats for which these entries hold probability $p$. This is the usual rule of sorting and accumulating up to
$p$, except that entries tied with the last admitted one, to $2^{-16}$ nats, are all admitted. The kernel finds
$\delta$ without sorting, by a 16-ary search over thresholds in five scans of the row, and costs 0.1--0.2\,ms more
per pass than temperature sampling on the RTX 3090.

\paragraph{Results.} \Cref{tab:sampling} gives the timing protocol of \cref{tab:single} under sampling. In FP32,
autoregressive decoding, the four \lmax{} rules and \ours{} commit the same tokens on all 128, 128 and 80 requests
of the three tasks in each of the three settings (closed batches of four requests, up to 256 new tokens). The
pipeline's passes are about $1.3\times$ as long as the round's in every setting. In BF16
the sampled text equals the autoregressive one on 28--83\% of the requests for \ours{} and 25--81\% for the best
\lmax{} rule: perturbed logits are near-tied more often than greedy ones.

\begin{table*}[!t]
  \centering
  \caption{\textbf{Sampling, Ouro-1.4B, H100, single request}, tokens per second; the number of blocks of the best
  \lmax{} rule is in parentheses. Tokens per pass: best rule\,/\,\ours{}.}
  \label{tab:sampling}
  \small
  \setlength{\tabcolsep}{6pt}
\begin{adjustbox}{max width=\linewidth}
  \begin{tabular}{llccccc}
    \toprule
    $T$, top-$p$ & task & AR & \lmax{} & \ours{}\oursmark & speedup & tok.\,/\,pass \\
    \midrule
    \multirow{3}{*}{0.7, 1}
    & GSM8K     & 150 & 776\,(1)  & \textbf{854}  & 1.10\,{\scriptsize [1.04, 1.16]} & 1.42\,/\,2.01 \\
    & HumanEval & 153 & 1109\,(4) & \textbf{1272} & 1.15\,{\scriptsize [1.09, 1.20]} & 2.03\,/\,2.92 \\
    & MT-Bench  & 153 & 440\,(2)  & 434           & 0.99\,{\scriptsize [0.95, 1.02]} & 0.79\,/\,1.01 \\
    \midrule
    \multirow{3}{*}{1, 0.7}
    & GSM8K     & 148 & 967\,(4)  & \textbf{1020} & 1.05\,{\scriptsize [1.00, 1.10]} & 1.87\,/\,2.54 \\
    & HumanEval & 151 & 1265\,(4) & \textbf{1503} & 1.19\,{\scriptsize [1.15, 1.22]} & 2.44\,/\,3.67 \\
    & MT-Bench  & 151 & \textbf{425}\,(1) & 404   & 0.95\,{\scriptsize [0.92, 0.99]} & 0.79\,/\,1.00 \\
    \midrule
    \multirow{3}{*}{1, 1}
    & GSM8K     & 149 & \textbf{537}\,(1) & 483 & 0.90\,{\scriptsize [0.80, 1.01]} & 0.98\,/\,1.14 \\
    & HumanEval & 153 & 664\,(4) & 667 & 1.00\,{\scriptsize [0.95, 1.07]} & 1.20\,/\,1.55 \\
    & MT-Bench  & 153 & \textbf{341}\,(1) & 309 & 0.91\,{\scriptsize [0.88, 0.94]} & 0.61\,/\,0.72 \\
    \bottomrule
  \end{tabular}
\end{adjustbox}
\end{table*}

\paragraph{The controller under sampling.} \Cref{tab:ctl-sampling} serves the stream of \cref{sec:exp-load} under
sampling, with one seed per request. In FP32 the controller and every arm commit the tokens of autoregressive
sampling on every request that finishes (32-request streams with one and four in flight, in both settings). The
controller is unchanged from greedy decoding: it uses the pipeline where drafts are accepted and the pass is not
full, and a round elsewhere. It is within $1\%$ of the best arm in hindsight at 15 of the 18 points; at 16 requests
it is $2\%$ below on GSM8K with top-$p$, and $8\%$ and $2\%$ below on GSM8K and MT-Bench without truncation.

\begin{table}[!htb]
  \centering
  \caption{\textbf{Under sampling the controller matches or exceeds the reference in geometric mean at each load.} Tokens per second over
  the fastest \lmax{} rule, Ouro-1.4B, H100, temperature 1, stream of 128 requests with $N$ in flight, geometric mean
  over GSM8K, HumanEval and MT-Bench; the lowest of the nine points in the last column.}
  \label{tab:ctl-sampling}
  \footnotesize
  \setlength{\tabcolsep}{3.5pt}
\begin{adjustbox}{max width=\linewidth}
  \begin{tabular}{lcccc}
    \toprule
    $N$ & 1 & 4 & 16 & lowest \\
    \midrule
    \multicolumn{5}{l}{\emph{top-$p$ 0.7}} \\
    controller\oursmark     & 1.07 & 1.03 & 1.05 & 0.99 \\
    pipeline\oursmark       & 1.07 & 0.97 & 0.82 & 0.77 \\
    narrowed round\oursmark & 0.91 & 0.98 & 1.06 & 0.86 \\
    one-block round         & 0.95 & 1.00 & 1.00 & 0.89 \\
    best arm in hindsight   & 1.08 & 1.04 & 1.06 & 1.00 \\
    \midrule
    \multicolumn{5}{l}{\emph{no truncation}} \\
    controller\oursmark     & 1.01 & 1.00 & 1.04 & 1.00 \\
    pipeline\oursmark       & 0.96 & 0.91 & 0.80 & 0.75 \\
    narrowed round\oursmark & 0.88 & 0.93 & 1.08 & 0.85 \\
    one-block round         & 0.98 & 1.00 & 1.00 & 0.94 \\
    best arm in hindsight   & 1.02 & 1.00 & 1.08 & 1.00 \\
    \bottomrule
  \end{tabular}
\end{adjustbox}
\end{table}

\section{Summarisation, a task outside \lmax{}'s benchmarks}\label{app:cnndm}
The seven tasks of the main text are the ones \lmax{} reports. As a task it does not report, we summarise news
articles: the first 128 articles of a seeded shuffle of the CNN/DailyMail test split~\citep{cnndm}, cut to their first
600 words, with the request ``Summarize the following news article in three sentences.''\ in the model's chat format.
The prompts have 126 to 1177 tokens (median 768), longer than those of any other task.

\paragraph{Speed.} Drafts are accepted for few tokens: the best round rule commits 1.15 tokens per pass. The
pipeline commits 1.58, in passes $1.26\times$ as long. For a single request on the H100 with the protocol of
\cref{tab:single}, \ours{} decodes 653 tokens per second, the best \lmax{} rule (two blocks) 597 and autoregressive
decoding 146: \ours{} is $1.09\times$ faster than the rule ($[1.04, 1.15]$) and $4.5\times$ faster than
autoregressive decoding. Under load the controller is $1.06\times$, $0.99\times$ and $1.09\times$ the best \lmax{}
rule with 1, 4 and 16 requests in flight, and the fixed pipeline $1.07\times$, $0.90\times$ and $0.79\times$
(\cref{tab:latency} gives the latencies of these streams).

\paragraph{Exactness and quality.} In FP32 the four \lmax{} rules and \ours{} commit the autoregressive tokens on
all 120 requests we ran in closed batches of two, and every arm and the controller do so on streams of 32 requests
with one and two in flight. In BF16 the text equals the autoregressive one on 53\% of 512 articles for \ours{} and
48\% for the two-block \lmax{} rule. ROUGE-L~\citep{rouge} against the reference highlights on these 512 articles
is 21.8 for autoregressive decoding, 21.7 for \lmax{} and 21.6 for \ours{}; the paired differences to
autoregressive decoding are $-0.11$ ($[-0.36, +0.13]$) and $-0.19$ ($[-0.41, +0.04]$).

\section{Per-request latency under load}\label{app:latency}
Throughput counts the tokens of all requests. \Cref{tab:latency} gives what one request sees in the same kind of
stream: its time per token, from its admission to its last token, and its longest pause between two commits. The
load is closed, with $N$ requests in flight and the next admitted when one finishes; arrival times are not
modelled, so these are latencies at a fixed load and contain no queueing. As for throughput, the prefill of a
prompt is not counted. The streams have 128 requests (80 for MT-Bench) in an order held out during development.

Over the twelve points the controller's median time per token is $0.93\times$ that of the best \lmax{} rule in
geometric mean and its 95th percentile $0.96\times$, at most $1.11\times$. The fixed pipeline's 95th percentile is
$1.10\times$ the rule's, up to $1.39\times$, and its longest pauses are $1.20\times$ as long: a pass that carries
the draft cells of 16 requests is long. The controller's longest pauses are $0.96\times$ the rule's in geometric
mean and at most 4.5\,ms longer, on GSM8K with four requests, where it runs the pipeline. In throughput the
controller is $1.06\times$ the best rule over these points and never below $0.99\times$.

\paragraph{A miss of 16\%.} On MT-Bench with 16 requests the controller stays with the one-block round and is
$16\%$ below the narrowed round, the best arm there. No miss on the streams of \cref{app:load} is as large, and the
cause is the record, not the cost model. These sessions have three loads where those have six. The narrowed round
had 2{,}340 request-passes on record, from the one-request load and the first passes with 16 requests, and they
counted 0.69 tokens per request and pass. Over the stream it commits 0.83; on this task the count of a single
request ranges from 0.4 to 2.3. With 0.83 its prediction puts the narrowed round $12\%$ ahead, enough to switch.
Above four requests it gives a thinly counted arm no further stretch, and the stream of 1{,}055 passes ends before
the record is renewed, after 8{,}000 passes; with one and four requests the low count put the narrowed round more
than $10\%$ behind, outside the band in which an arm is measured again. We then served the same stream with the six
loads of \cref{app:load}. With two requests the narrowed round is predicted within that band and is measured again,
its count rises to 0.83, and the controller runs it with 8, 16 and 32 requests, within $0.7\%$ of the best arm.

\begin{table*}[!htb]
  \centering
  \caption{\textbf{Per-request latency at a fixed load: the controller reduces tail latency relative to the fixed pipeline at 16 requests.} Ouro-1.4B, H100, greedy decoding, $N$ requests in flight. Per request: milliseconds per generated
  token (median and 95th percentile over requests) and the 95th percentile of the longest pause between two commits
  (ms). The rule is the \lmax{} rule with the highest throughput at that point.}
  \label{tab:latency}
  \footnotesize
  \setlength{\tabcolsep}{5pt}
  \begin{tabular}{llccccccccc}
    \toprule
    & & \multicolumn{3}{c}{best \lmax{} rule} & \multicolumn{3}{c}{pipeline\oursmark} & \multicolumn{3}{c}{controller\oursmark} \\
    \cmidrule(lr){3-5}\cmidrule(lr){6-8}\cmidrule(lr){9-11}
    task & $N$ & p50 & p95 & pause & p50 & p95 & pause & p50 & p95 & pause \\
    \midrule
    \multirow{3}{*}{GSM8K} & 1 & 0.91 & 1.36 & 13 & 0.76 & 1.22 & 11 & 0.76 & 1.22 & 11 \\
 & 4 & 1.09 & 1.52 & 12 & 1.07 & 1.71 & 16 & 1.06 & 1.70 & 16 \\
 & 16 & 1.77 & 2.52 & 18 & 2.08 & 3.22 & 32 & 1.74 & 2.42 & 18 \\
\midrule
\multirow{3}{*}{HumanEval} & 1 & 0.59 & 0.92 & 21 & 0.47 & 0.73 & 11 & 0.47 & 0.73 & 11 \\
 & 4 & 0.81 & 1.23 & 16 & 0.65 & 1.02 & 16 & 0.66 & 1.02 & 16 \\
 & 16 & 1.36 & 1.80 & 18 & 1.36 & 2.09 & 32 & 1.38 & 1.83 & 17 \\
\midrule
\multirow{3}{*}{MT-Bench} & 1 & 2.07 & 2.97 & 9 & 1.93 & 3.30 & 11 & 2.07 & 2.97 & 9 \\
 & 4 & 2.35 & 3.37 & 11 & 2.57 & 4.29 & 14 & 2.36 & 3.36 & 11 \\
 & 16 & 3.46 & 5.28 & 17 & 4.11 & 7.34 & 25 & 3.51 & 5.35 & 17 \\
\midrule
\multirow{3}{*}{CNN/DM} & 1 & 1.97 & 3.03 & 15 & 1.79 & 3.06 & 13 & 1.81 & 3.07 & 13 \\
 & 4 & 2.26 & 3.61 & 13 & 2.55 & 4.31 & 18 & 2.23 & 3.63 & 16 \\
 & 16 & 4.19 & 6.35 & 23 & 5.36 & 8.50 & 36 & 3.80 & 6.06 & 21 \\
    \bottomrule
  \end{tabular}
\end{table*}

\section{Inkling~2~Mini: weight reads per schedule}\label{app:inkling}
Inkling~2~Mini is a mixture-of-experts model whose middle layers loop three times; a research checkpoint of the
same architecture was trained to run with two to five loops. Neither ships a drafter that can draft while the
target's states are in flight, so we run the drafter-free pipeline, which uses the first loop's readout as the guess
(as on Dory). Our backend for this model executes the cells of a pass group by group, so its times say nothing about
an optimised engine. We therefore report what each schedule does and what it would have to read: the passes per
token, the layer calls on the critical chain, and the bytes of weights a pass reads when the cells of each layer are
batched, from the released storage formats (\cref{tab:inkling}). The pipeline matched the AR tokens in the runs in \cref{tab:inkling}.

\begin{table*}[!t]
  \centering
  \caption{\textbf{Inkling: what the drafter-free pipeline saves.} H100, BF16, GSM8K / HumanEval, 4 prompts each, 96
  tokens. Ratios are over autoregressive decoding with the same number of loops.}
  \label{tab:inkling}
  \small
  \begin{tabular}{llcccc}
    \toprule
    weights & loops & tokens / pass & replaced / token & layer calls (ratio) & bytes read (ratio) \\
    \midrule
    research & 2 & 0.96 / 0.87 & 0.04 / 0.14 & 1.44 / 1.31 & 1.14 / 1.07 \\
    research & 3 & 0.89 / 0.84 & 0.04 / 0.07 & 1.79 / 1.69 & 1.24 / 1.20 \\
    research & 4 & 0.87 / 0.83 & 0.01 / 0.02 & 2.18 / 2.08 & 1.38 / 1.35 \\
    research & 5 & 0.83 / 0.81 & 0.01 / 0.02 & 2.50 / 2.45 & 1.47 / 1.48 \\
    released (Mini) & 3 & 0.65 / 0.58 & 0.21 / 0.30 & 1.30 / 1.16 & 0.94 / 0.86 \\
    \bottomrule
  \end{tabular}
\end{table*}

On the research checkpoint the schedule works as on the dense models: with three loops it commits 0.84--0.89 tokens
per pass against 0.33 for autoregressive decoding, and the gain grows with the number of loops. The bytes do not
follow. The pipeline nearly halves the dense projections read per token (2.90 to 1.58\,GB with three loops), but the
three cells of a pass in a looped layer route to 15.7 distinct experts on average, against 8 for one cell, so the
experts read per token do not fall (1.84 to 1.94\,GB). At three to five loops on the research checkpoint, the AR-to-pipeline byte ratio is
$1.2$--$1.5\times$ and the layer-call ratio is $1.7$--$2.5\times$. These are proxies for two different
bottlenecks. The released
Mini checkpoint was not trained with an early exit: a fifth to a third of the guesses are replaced, and the pipeline
would read more bytes per token than autoregressive decoding.

\section{Extended related work}\label{app:related}
\paragraph{Self-speculative decoding and early exits.} A model can draft for itself with part of its own depth.
Draft \& Verify~\citep{draftverify} skips layers, LayerSkip~\citep{layerskip} and Kangaroo~\citep{kangaroo} exit
early, and SWIFT~\citep{swift} chooses the skipped layers on the fly; \citet{sdsurvey} survey this literature. In a
looped model the shallow path ends at a loop boundary. The training-free decoders of \cref{sec:related} read their
guesses there, and Dory's trained first-loop exit is what the drafter-free pipeline guesses from (\cref{app:dory}).

\paragraph{Further decoders for looped models.} DAS~\citep{das} lets shallow queries read the values of deeper loops,
and Foresight~\citep{foresight} adds early logits and a small draft tree to a training-free pipeline.
\citet{specloop} analyse the draft depth empirically. Late Entry~\citep{lateentry} fine-tunes the model so that new
tokens run only its last loops, which changes the model that is decoded. Coherent parallel drafting~\citep{cpd}
couples the drafter's sampling with the recurrent computation so that block drafts stay accepted under sampling;
it keeps the noise of a position fixed across the drafter's refinement rounds. \ours{} fixes the noise of a position across the drafter and all planes, so that their comparisons remain token equality (\cref{sec:method,app:exact}). LOON~\citep{loon} and
LoopTransX~\citep{looptransx} bring self-speculative decoding of looped models to mobile NPUs, where the cost of a
pass is set by weight loading as it is here by weight reading.

\paragraph{Overlap, cost and serving.} PaPaSpec~\citep{papaspec} runs a 16-token block drafter for an ordinary
model concurrently with verification: the drafter sits on a second GPU, reads the target's hidden states as they are
computed, and drafts for several guessed outcomes of the verification. \ours{} overlaps on one GPU, inside the
passes of the looped target, and resolves a draft at every plane instead of guessing the outcome. That the tokens
accepted per step do not determine the speed is by now a common finding: \citet{oracle} select draft trees with a
device-calibrated time model, \citet{steplevel} report step-level gains that vanish in served trajectories, and
SSSD~\citep{sssd} sets the speculation length from the batch size with a roofline model; LightSpec~\citep{lightspec}
and TurboSpec~\citep{smartspec} adapt the speculation to the load from measured acceptance. We measure how drafter design affects both committed tokens and time per pass
(\cref{sec:cost}), and use a separate device calibration for online schedule selection. For mixture-of-experts models with loops, LoopSeer~\citep{loopseer}
verifies synchronously under a draft budget because pipelining across loops enlarges the set of experts a pass
reads, which is what we measure on Inkling (\cref{app:inkling}). LoopServe~\citep{loopserve} and
MixLoop~\citep{mixloop} schedule requests of different depths at the granularity of a loop step; they serve
early-exit and fixed-depth requests and are complementary to the choice of the speculative schedule.

\end{document}